\PassOptionsToPackage{table}{xcolor}
\documentclass[acmsmall,nonacm]{acmart}

\usepackage{amsmath}
\usepackage{amsfonts}
\usepackage{array}
\usepackage{booktabs}
\usepackage{flafter}
\usepackage{enumitem}
\usepackage{listings}
\usepackage{makecell}
\usepackage{microtype}
\IfFileExists{libertine.sty}{}{\microtypesetup{expansion=false}}
\usepackage{multirow}
\usepackage{pifont}
\usepackage{tabularx}
\usepackage{tikz}
\usepackage[most]{tcolorbox}
\usepackage{xspace}
\usetikzlibrary{arrows.meta,backgrounds,calc,fit,positioning,shapes.geometric}

\definecolor{lensblue}{RGB}{43,91,142}
\definecolor{lensbluefill}{RGB}{225,237,248}
\definecolor{lensgreen}{RGB}{54,125,91}
\definecolor{lensgreenfill}{RGB}{225,242,233}
\definecolor{lensorange}{RGB}{173,95,25}
\definecolor{lensorangefill}{RGB}{252,239,218}
\definecolor{lensgray}{RGB}{80,84,88}
\definecolor{lensgrayfill}{RGB}{241,242,243}
\definecolor{lensred}{RGB}{150,45,45}

\newsavebox{\lenscapturetable}

\newcommand{\spacedrunin}[1]{\par\addvspace{0.7\baselineskip}\noindent\textit{#1}\enspace}
\newcolumntype{Y}{>{\raggedright\arraybackslash}X}
\newcolumntype{C}{>{\centering\arraybackslash}p{0.065\linewidth}}

\setlist[itemize]{leftmargin=*,itemsep=1pt,topsep=2pt}
\setlist[enumerate]{leftmargin=*,itemsep=1pt,topsep=2pt}
\lstdefinestyle{tap}{
  basicstyle=\ttfamily\scriptsize,
  columns=fullflexible,
  keepspaces=true,
  frame=single,
  framerule=0.3pt,
  rulecolor=\color{lensgray},
  backgroundcolor=\color{lensgrayfill},
  breaklines=true,
  aboveskip=4pt,
  belowskip=3pt
}

\AtBeginDocument{}
\hypersetup{hidelinks}

\apptocmd{\thebibliography}{\clubpenalty=10000\widowpenalty=10000}{}{}

\acmJournal{PACMNET}
\setcopyright{none}
\copyrightyear{2027}
\acmYear{2027}
\acmDOI{}

\begin{document}
\raggedbottom

\title[LENS]{LENS: A Log-Evidence-Grounded Neuro-Symbolic Agent for Large-Scale Analytics over 5G Log Traces}

\author{Ali Mamaghani}
\authornote{Both authors contributed equally to this research.}
\affiliation{%
  \institution{University of California, San Diego}
  \city{La Jolla}
  \state{CA}
  \country{USA}}
\email{amamaghani@ucsd.edu}

\author{Narendran Srinivasan}
\authornotemark[1]
\affiliation{%
  \institution{Texas A\&M University}
  \city{College Station}
  \state{TX}
  \country{USA}}
\email{narrow.end.run@tamu.edu}

\author{Qingyuan Zheng}
\affiliation{%
  \institution{University of California, San Diego}
  \city{La Jolla}
  \state{CA}
  \country{USA}}
\email{qiz066@ucsd.edu}

\author{Sushila Seshasayee}
\affiliation{%
  \institution{University of California, San Diego}
  \city{La Jolla}
  \state{CA}
  \country{USA}}
\email{sseshasa@ucsd.edu}

\author{Ushasi Ghosh}
\affiliation{%
  \institution{University of California, San Diego}
  \city{La Jolla}
  \state{CA}
  \country{USA}}
\email{ughosh@ucsd.edu}

\author{Srinivas Shakkottai}
\affiliation{%
  \institution{Texas A\&M University}
  \city{College Station}
  \state{TX}
  \country{USA}}
\email{sshakkot@tamu.edu}

\author{Dinesh Bharadia}
\affiliation{%
  \institution{University of California, San Diego}
  \city{La Jolla}
  \state{CA}
  \country{USA}}
\email{dineshb@ucsd.edu}

\renewcommand{\shortauthors}{Mamaghani et al.}

\begin{abstract}
Logs are the language of engineered systems. In 5G networks, log traces can
span millions of lines and use implementation-specific formats. Answering an
analytical question, such as how many packets of one user crossed a layer or
how long a step took, requires evidence scattered across the log trace.
A database makes full-log computation possible, but a language model must
still translate the request into implementation events, identify the relevant
records, and relate them correctly. Sensitive operational detail motivates
processing near the network on operator-controlled infrastructure, where
limited compute favors smaller open-weight models. We present LENS, a
neuro-symbolic agentic pipeline whose ontology connects operator descriptions
to implementation events and identifies the relationships needed to assemble
evidence. At query time, an ontology-guided Translator produces a structured
question, a Planner specifies the evidence and computation, and an Executor
realizes the checked plan through SQL over DuckDB. We evaluate LENS on three
one-million-line 5G log traces and 300 analytical tasks, with answers and both
technical and natural-language question forms verified by humans. Aggregated
across the three captures, LENS raises a 31B open model's natural-language
accuracy from 41.3\% to 87.7\% over direct SQL access to raw records, while
tokens per correct answer fall from 280k to 27k. Technical accuracy rises
from 65.7\% to 97.7\%, with tokens per correct answer falling from 81k to
25k. The open models gain accuracy on every capture and both question forms,
while the frontier model performs better with direct SQL access.

\end{abstract}



\maketitle

\section{Introduction}
\label{sec:intro}

Log traces expose the internal operation of engineered systems, but using
them to answer an operator's question requires more than finding a relevant
line. Consider a 5G operator asking \emph{how many packets of one user entered
a processing stage, or how long they waited there}. A base station records
these events across its protocol stack, interleaved with those of other users.
Fine-grained instrumentation can produce a million records in minutes~\citep{scout}.
Answering such questions across a large log trace places substantial reasoning
demands on a language model, which must identify the relevant records and relate
their events. These records also expose device identifiers and operational
detail, motivating analysis near the network on operator-controlled
infrastructure, where available compute limits model size.
\emph{How can we accurately answer natural-language questions about log traces
using only small open-weight models running on limited local compute?}

Our approach makes event meanings and evidence relationships explicit before
the model constructs the computation. First, the operator's description must
be connected to the implementation's vocabulary. An operator may describe
the layer that numbers and ciphers traffic, whereas the log records an entry
marker for the packet data convergence protocol (PDCP)~\citep{3gpp38323}.
A layer name alone does not specify a processing boundary or distinguish data
from signalling traffic. Standards describe protocol functions, while
developers choose instrumentation markers. The assistant must connect
\emph{what the operator means} to \emph{what the implementation records}.

That connection identifies the events, but their evidence may still be
scattered across the log trace. Different stages expose different identifiers.
For example, a tunnel record carries a tunnel identifier but may omit the user
equipment (UE) identifier. Answering a question about one user then requires
another record that associates the user with the tunnel. Latency questions
add a further choice: which end event should be paired with each start before
computing the requested statistic? The answer depends on selecting the records and relating them correctly.

These choices must be resolved over the complete log trace. Presenting it to
a language model exceeds the context available at this scale, while
truncation can remove evidence needed for an exact count. Programmatic
execution permits full-log computation, but evidence selection remains the
model's task. In one example, a 31B model with SQL access assumes that tunnel
and user identifiers are equal, returning a plausible but incorrect count.
A frontier model may resolve such choices through extended reasoning, but
remote hosting differs from running an open model beside the logs. Smaller
models need knowledge and structure to use programmatic computation correctly.

LENS addresses this challenge through an ontology and an explicit analysis
plan. The ontology associates reviewed protocol and instrumentation knowledge
with the log's events, templates, fields, and observed relationships. It
serves two purposes: \emph{translating the request into technical events} and
\emph{identifying how the necessary evidence can be connected}. An
ontology-guided \emph{Translator} first produces a structured question. A
\emph{Planner} uses that interpretation to specify the records, relationships,
and computations needed for the answer. After validation, an \emph{Executor}
realizes the accepted plan through SQL over DuckDB. LENS is neuro-symbolic:
models interpret intent and plan the analysis, while explicit knowledge and
database operations ground the answer.

We evaluate LENS on three one-million-line 5G captures and 300 analytical
tasks that exercise evidence selection, event matching, and arithmetic.
Each task has a technical form naming log markers and a natural-language
form describing their function. Humans verify both forms and their shared
answer. The captures vary user population, traffic balance, and record
diversity under common instrumentation, testing whether the benefit recurs
across these settings.

The results show that \emph{richer representation and explicit translation
and planning work together}. Direct enrichment has a mixed effect, whereas
complete LENS improves every open model on both forms in all three captures.
Averaged across captures, the 31B model's natural-language accuracy rises
from 41.3\% with direct SQL over raw records to 87.7\%, while tokens per
correct answer fall from 280k to 27k. Its technical accuracy rises from 65.7\%
to 97.7\%. The frontier model performs strongly with direct SQL access and
loses a small amount of accuracy under LENS. Structure helps smaller models
interpret ordinary questions and assemble evidence.

We make three contributions:
\begin{itemize}
  \item We construct an ontology that connects operator descriptions and
  protocol concepts to implementation events, their record forms, and
  relationships. It supplies both the meanings needed to interpret a question
  and the links needed to assemble its evidence.
  \item We develop a neuro-symbolic agentic method that separates question
  interpretation, evidence planning, and execution. Structured intermediate
  representations expose event choices, identifier bridges, and computations
  for checking before database operations produce an answer.
  \item We show, through a human-verified paired benchmark across three 5G
  captures, that the combined representation and translation/planning approach
  improves open-model accuracy, with joint accuracy and token-efficiency gains
  for the smaller models. Comparisons across data views, question forms, and
  model sizes establish where this structure is most useful.
\end{itemize}

\section{5G Logs and Analytical Questions}
\label{sec:setup}

A 5G base station records packet processing across protocol layers, from
tunnel transport to radio transmission. The standards define these functions:
GTP-U transports traffic through tunnels~\citep{3gpp29281}, PDCP numbers and
ciphers packets~\citep{3gpp38323}, radio link control (RLC) segments
them~\citep{3gpp38322}, and medium access control (MAC) assembles
transmissions~\citep{3gpp38321}. The instrumentation chooses the
markers and record formats used to observe their implementation. A line
template groups records with the same text structure and variable fields.
Our captures contain 42 named events, of which 21 appear in more than one line template.
An event name therefore identifies a processing stage but may leave several
record forms from which to select the evidence.

\label{sec:packet}
Two records from capture A illustrate the information exposed at different
stages:
\par\noindent\begin{minipage}{\linewidth}
\begin{lstlisting}[style=tap]
[GTPU] [DL_GTP_START] pdu_len=76 teid=0x000002
[PDCP] ue=1 DRB1 DL: [DL_PDCP_START] sdu_len=60 sn=0 count=1
\end{lstlisting}
\end{minipage}\par

These excerpts omit timestamps and logging prefixes. The tunnel record names
a tunnel identifier (\texttt{teid}) but no user, while the PDCP record names a
user (\texttt{ue}) and a sequence number. Records from different users and
stages are interleaved throughout the log trace. Their relationships must be
established from the fields and other record forms, rather than assumed from
adjacency in the file.

\label{sec:questions}
We study four analytical families: event counts, counts of matched start/end
events, mean latency between paired events, and latency spread expressed as
population standard deviation or variance. Each requires selecting records
within the question's scope before computing the answer.

We express each task in technical and natural-language forms. The two
wordings have identical user, scope, requested quantity, and verified answer. A \emph{technical question} names
implementation markers, while a \emph{natural-language question} describes
their function. Table~\ref{tab:families} gives three paired examples. The latter
form adds interpretation of event meaning to the evidence assembly and
computation required by both forms.

\begin{table}[htbp]
  \caption{Three underlying questions from capture A, each expressed in technical
  and natural-language form with the same verified answer. All specify data
  traffic only.}
  \label{tab:families}
  \small
  \begin{tabularx}{\linewidth}{@{}p{0.18\linewidth}YY@{}}
    \toprule
    Task and answer & Technical wording & Natural-language wording \\
    \midrule
    Event count\newline 5,680 &
      For UE 3, what is the count of DL\_PDCP\_START events? &
      For user 3, how many times did a packet enter the layer that numbers,
      ciphers and orders traffic? \\
    \addlinespace
    Matched count\newline 7,536 &
      For UE 3, what is the matched count from DL\_DU\_F1-U\_to\_RLC\_EnQ to
      DL\_RLC\_F1-U\_to\_RLC\_DeQ? &
      For user 3, how many packets could be followed all the way through the
      step it takes to hand a packet from the radio-site interface over to the
      link layer? \\
    \addlinespace
    Mean latency\newline 4.494\,$\mu$s &
      For UE 3, what is the mean latency of a packet from
      DL\_PDCP\_UE\_EXEC\_EnQ to DL\_PDCP\_UE\_EXEC\_DeQ ($\mu$s)? &
      For user 3, on average how long did it take for a packet to wait on that
      user's dedicated processing worker, in~microseconds? \\
    \bottomrule
  \end{tabularx}
\end{table}

\label{sec:truth}
Matching questions require a common definition of which records form a pair.
Our answer convention first restricts each event set to the requested user,
using identifier relationships when needed. A start then pairs with the first
eligible end at or after it, and an end may close several starts. Pairing is
partitioned by user when both event sets expose that field and otherwise uses
the already restricted sets without a further partition. Matched count is the
number of starts with an eligible end, with unmatched starts discarded.
Latency is the difference between paired timestamps, and spread uses the
population statistic over those differences. The data-traffic restriction
excludes signalling records and retains records that state no bearer. These
conventions define the computation shared by all variants.
Section~\ref{sec:eval} describes how we select and verify benchmark tasks.

\section{Why These Questions Are Hard}
\label{sec:hard}

Giving a model SQL access to the full log database makes every record
available for computation. It does not tell the model which records answer a
question or how they should be related. We illustrate three such errors in
direct SQL access by gemma-4-31b, then examine the cost of leaving these choices
to query-time exploration. The examples motivate explicit knowledge about the
evidence and a plan for computing with it.

\spacedrunin{An event marker is not a unique record form.}
In capture A, \texttt{DL\_PDCP\_START} appears in three templates that distinguish
data and signalling bearers. For user~3's data-traffic count, the direct query
selects a data template together with a signalling template and returns
5,681 rather than 5,680. The SQL runs and the answer is plausible, but the
selected evidence violates the question's scope. Correct selection therefore
requires the attributes of a record form as well as its event name.

\spacedrunin{The target record may not name the user.}
In capture C, \texttt{DL\_GTP\_DeQ} records carry a tunnel identifier but no user.
Asked for user~6's event count, the direct run selects
\texttt{teid=0x000006}, implicitly equating a tunnel identifier with a user
identifier. It returns 859 rather than 483. The missing association is
available on other record forms that carry both identifiers. Such a form
provides a bridge: first find the user's tunnel identifiers, then select target
records carrying those identifiers. These relationships identify the user
across record forms.

\spacedrunin{Matching events requires an explicit pairing rule.}
For user~1's mean latency between the
\texttt{DL\_RLC\_SEND\_\allowbreak NEXT\_SEG\_START} and end events in capture C, the direct
query joins on equal sequence number and accepts any later end. A start can
therefore match ends from much later packets. The resulting mean is
236.07\,$\mu$s, compared with the verified 0.538\,$\mu$s. The required
computation first selects the appropriate templates and user, then pairs each
start with the nearest eligible end at or after it. An explicit plan fixes
the selection, pairing, and aggregation choices.

\spacedrunin{Unguided exploration consumes the budget.}
When evidence choices remain implicit, the model must discover them by
listing templates, sampling records, and trying queries. Each intermediate
result adds to its conversation. Across the pooled benchmark, Gemma with direct access
uses 53k tokens per attempted technical question and 116k per natural-language
question, compared with about 24k in either form for the same model in LENS. Omitting
event markers adds an interpretation task to this exploration.
Section~\ref{sec:results} examines accuracy and token efficiency together.

These cases identify the knowledge an analysis needs before computation.
Template attributes determine which records satisfy the scope, and identifier
relationships connect the records that establish user membership. An explicit
plan then fixes the pairing and aggregation rules. For the natural-language
forms in \S\ref{sec:questions}, reviewed event meanings also connect the
operator's description to the implementation's vocabulary. LENS combines these
interpretation and evidence-assembly roles in its ontology, then uses the plan
to make the required computation explicit.

\section{LENS}
\label{sec:lens}

LENS combines reusable knowledge of a system's logging behavior with a
question-specific plan for assembling evidence and computing an answer.
Its architecture separates offline preparation of the log database and
ontology from online translation, planning, and execution. We describe the
workflow, ontology construction, and checked execution below.

\subsection{Overview}
\label{sec:overview}

\begin{figure}[htbp]
  \centering
  \begin{tikzpicture}[
      font=\fontsize{9}{10}\selectfont,
      agent/.style={draw=lensblue, fill=lensbluefill, rounded corners=3pt,
        minimum width=22mm, minimum height=13mm, align=center, line width=0.7pt},
      store/.style={draw=lensgreen, fill=lensgreenfill, rounded corners=3pt,
        minimum height=10mm, align=center, line width=0.7pt},
      io/.style={draw=lensgray, fill=lensgrayfill, rounded corners=3pt,
        minimum width=16mm, minimum height=9mm, align=center},
      flow/.style={-{Latex[length=2mm]}, line width=0.8pt, draw=lensgray},
      know/.style={-{Latex[length=2mm]}, line width=0.8pt, draw=lensgreen},
      loop/.style={-{Latex[length=2mm]}, line width=0.8pt, draw=lensorange},
      lbl/.style={font=\fontsize{8}{9}\selectfont, text=lensgray, align=center},
      looplbl/.style={font=\fontsize{8}{9}\selectfont, text=lensorange, align=center}]
    \node[io] (q) {Question};
    \node[agent, right=5mm of q] (f) {\textbf{Translator}\\[-1pt]{\fontsize{8}{9}\selectfont produces a}\\[-2pt]{\fontsize{8}{9}\selectfont structured question}};
    \node[agent, right=8mm of f] (p) {\textbf{Planner}\\[-1pt]{\fontsize{8}{9}\selectfont writes the}\\[-2pt]{\fontsize{8}{9}\selectfont analysis plan}};
    \node[agent, right=16mm of p] (e) {\textbf{Executor}\\[-1pt]{\fontsize{8}{9}\selectfont interprets the plan}\\[-2pt]{\fontsize{8}{9}\selectfont through SQL}};
    \node[io, right=6mm of e] (a) {Answer};
    \path (f.north) -- (p.north) coordinate[pos=0.5] (mid);
    \node[store, above=9mm of mid, minimum width=62mm, minimum height=13mm] (o)
      {\textbf{Ontology} {\fontsize{8}{9}\selectfont (built offline)}\\[-1pt]
       {\fontsize{8}{9}\selectfont event catalogue $\cdot$ templates}\\[-1pt]
       {\fontsize{8}{9}\selectfont field contracts $\cdot$ transitions}};
    \node[store, minimum width=34mm, minimum height=13mm] (db)
      at ([xshift=8mm]o.center -| e.center)
      {\textbf{DuckDB view}\\[-1pt]{\fontsize{8}{9}\selectfont raw or enriched records}};
    \draw[flow] (q) -- (f);
    \draw[flow] (f) -- (p);
    \draw[flow] ([yshift=-2mm]p.east) -- node[lbl, below] {plan} ([yshift=-2mm]e.west);
    \draw[flow] (e) -- (a);
    \draw[know] (o.south -| f.north) ++(0,0) -- (f.north) node[lbl, pos=0.5, left] {catalogue};
    \draw[know] (o.south -| p.north) -- (p.north) node[lbl, pos=0.5, left] {fields and\\relationships};
    \draw[loop] ([xshift=-3mm]e.north) -- node[looplbl, left] {SQL} ([xshift=-3mm]db.south -| e.north);
    \draw[loop] ([xshift=3mm]db.south -| e.north) -- node[looplbl, right] {rows or error} ([xshift=3mm]e.north);
    \draw[loop] (f.south) to[out=-35, in=-145, min distance=5mm] node[looplbl, below] {repair} (f.south);
    \draw[loop] (p.south) to[out=-35, in=-145, min distance=5mm] node[looplbl, below] {repair} (p.south);
    \draw[loop, dashed] ([yshift=3mm]e.west) -- node[looplbl, above] {replan} ([yshift=3mm]p.east);
  \end{tikzpicture}
  \caption{LENS at question time. The Translator interprets the request using
  event meanings. The Planner uses the ontology's fields and relationships to
  specify evidence assembly and computation. The Executor runs the accepted
  plan against the database. Orange arrows show execution and repair.}
  \Description{Pipeline diagram: question, Translator, Planner, Executor, answer.
  The ontology feeds the Translator and Planner. The Executor exchanges SQL and
  results with the database. Translator and Planner have repair loops.
  Execution feedback can return the plan to the Planner.}
  \label{fig:pipeline}
\end{figure}
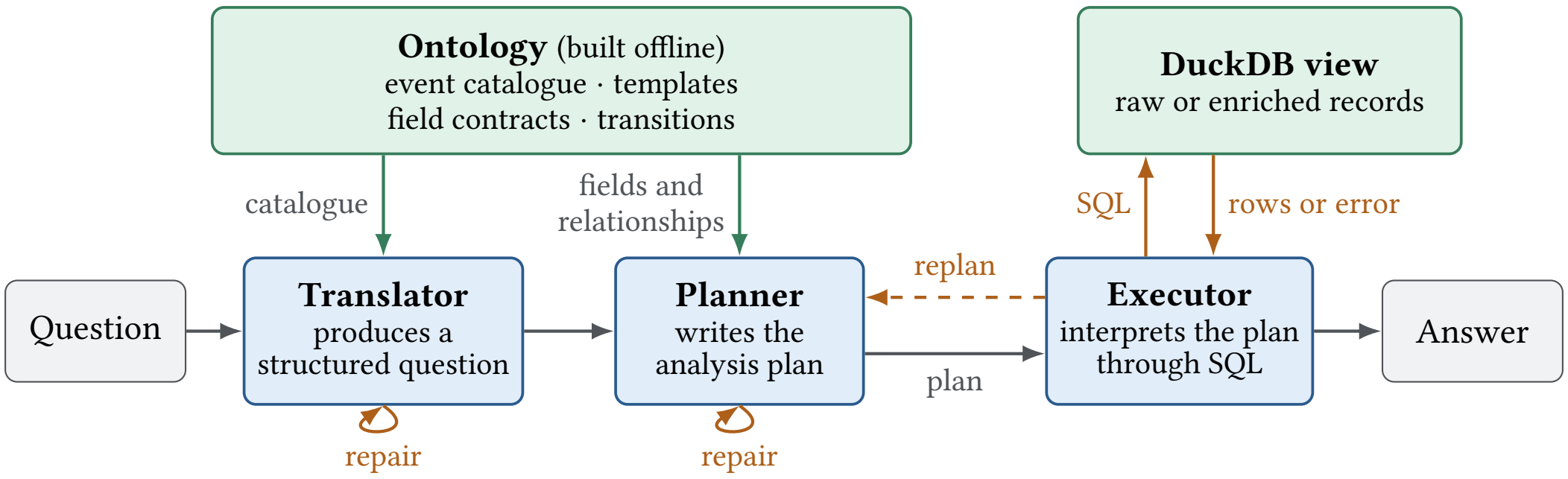

Offline, LENS structures the log trace in DuckDB and builds an ontology
connecting domain concepts to events, line templates, fields, and
relationships. These artifacts support the online architecture in
Figure~\ref{fig:pipeline}: the ontology guides interpretation and evidence
selection, while the database performs computations over the complete log trace.

Figure~\ref{fig:pipeline} follows a question from left to right. The
ontology-guided \emph{Translator} produces a structured question specifying
the events, requested quantity, and constraints. The \emph{Planner} resolves
these choices into an analysis plan over the available records. The
\emph{Executor} interprets the accepted plan through SQL calls and returns
the answer. The Executor receives the question, plan, and database metadata.
The ontology guides only translation and planning.

Deterministic checks validate the structured question and plan before they
reach the next stage. Diagnostics allow at most one repair per stage, while
execution feedback allows at most one replan.

\subsection{Ontology content and construction}
\label{sec:ontology}

\begin{figure}[htbp]
  \centering
\begin{tikzpicture}[
    x=1mm,y=1mm,
    font=\fontsize{8}{9.5}\selectfont,
    stage/.style={draw=lensblue,fill=lensbluefill,rounded corners=2pt,
      line width=0.65pt,align=center,inner sep=3pt,minimum height=17mm},
    artifact/.style={draw=lensgreen,fill=lensgreenfill,rounded corners=2pt,
      line width=0.65pt,align=center,inner sep=3pt},
    flow/.style={-{Latex[length=1.7mm,width=1.2mm]},draw=lensblue,line width=0.75pt},
    knowledge/.style={-{Latex[length=1.7mm,width=1.2mm]},draw=lensgreen,line width=0.75pt},
    labeltext/.style={font=\fontsize{7.5}{8.5}\selectfont,text=lensgray,
      fill=white,inner sep=1pt,align=center}]

  \node[draw=lensgray,fill=lensgrayfill,rounded corners=2pt,
    text width=16mm,minimum height=13mm,align=center,inner sep=2pt] (raw) at (14,26)
    {Raw\\log trace};
  \node[artifact,text width=29mm,minimum height=20mm] (domain) at (14,0)
    {\textbf{Reviewed domain}\\\textbf{knowledge}\\[2pt]
     Protocol concepts\\Event catalogue\\Field meanings};
  \node[stage,text width=31mm] (structure) at (64,26)
    {\textbf{Structure log trace}\\[2pt]
     Discover templates\\Extract fields and attributes};
  \node[stage,text width=31mm] (relations) at (64,0)
    {\textbf{Derive relationships}\\[2pt]
     Shared-field links\\Observed transitions};
  \node[draw=lensorange,fill=yellow!13,rounded corners=2pt,
    text width=31mm,minimum height=17mm,line width=0.65pt,
    align=center,inner sep=3pt] (db) at (119,26)
    {\textbf{DuckDB and query views}\\[2pt]
     One structured row\\per original log line};
  \node[artifact,text width=31mm,minimum height=17mm] (ontology) at (119,0)
    {\textbf{Trace analytics}\\\textbf{ontology}\\[2pt]
     Events, templates, fields,\\and relationships};

  \draw[flow] (raw.east) -- (structure.west);
  \draw[flow] (structure.south) -- (relations.north);
  \draw[flow] (relations.east) -- (ontology.west);
  \draw[flow] (structure.east) --
    node[labeltext,above=0.7mm] {structured rows} (db.west);

  \draw[flow] ([yshift=-6mm]structure.east) -- (94,20) -- (94,5) --
    ([yshift=5mm]ontology.west);
  \node[labeltext] at (94,13) {template contracts};
  \draw[knowledge] (domain.east) -- (36,0) -- (36,20) --
    ([yshift=-6mm]structure.west);
  \node[labeltext] at (36,13) {extraction rules};

  \draw[knowledge] (domain.south) -- (14,-16) --
    node[labeltext,above=0.6mm] {domain meanings} (119,-16) -- (ontology.south);
\end{tikzpicture}
  \caption{Offline construction combines reviewed domain knowledge with log
  evidence. Template contracts and observed relationships connect event
  meanings to the records needed for analysis. Structured records also
  populate DuckDB. The capture-specific build is deterministic.}
  \Description{Reviewed domain knowledge feeds log structuring and ontology
  assembly. The raw log trace is structured into templates, field values,
  and attributes. Shared-field links and observed transitions are derived
  from these records. Template contracts also feed ontology assembly
  directly. Structured records separately populate DuckDB and its query views.
  All arrows follow orthogonal routes without crossings.}
  \label{fig:build}
\end{figure}
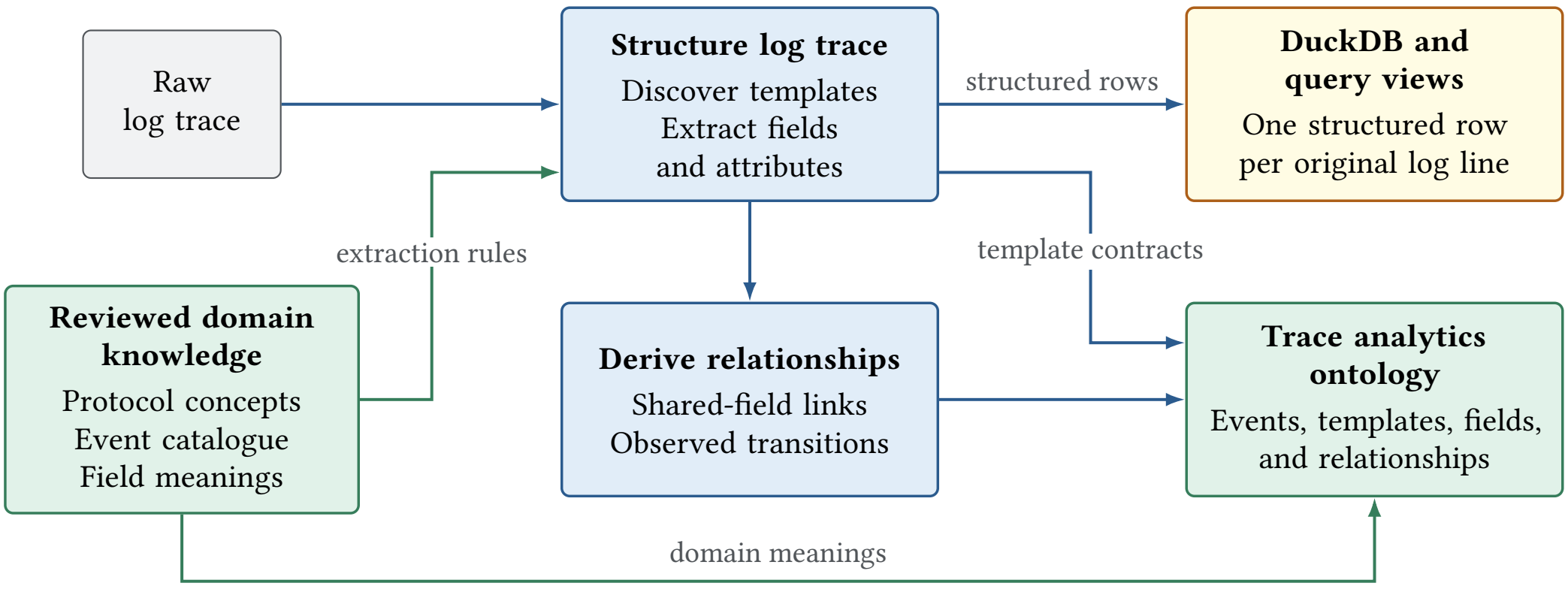

Figure~\ref{fig:build} combines reviewed domain knowledge with capture-derived
evidence. For the evaluated 5G implementation,
the domain inputs describe 42 events and map 38 fields, prepared with model
assistance and checked by a person. They associate developer-defined markers
with protocol functions and relevant 3GPP
passages~\citep{3gpp38323,3gpp38322,3gpp38321,3gpp29281}. For example,
DL\_GTP\_START marks the start of downlink tunnel processing at the base
station, and \texttt{teid} denotes a tunnel identifier. These meanings let the
Translator connect a functional request to the implementation's vocabulary.

\label{sec:row}
Capture-specific construction identifies the record forms and fields
available to answer that request. LENS groups log lines into templates and
stores one structured row per original line in DuckDB. Each row retains the
line number, timestamp, raw text, and template identity, preserving the
connection to the source evidence. Parsed columns expose fields such as user
and sequence number. Semantic attributes identify the event, protocol layer,
processing stage, bearer class, and direction. The ontology records each
template's available fields and attributes as its \emph{contract}.

Engineered protocol stages execute according to programmed dependencies,
leaving recurring event sequences in the log trace. Shared identifiers and
observed transitions provide evidence of how these processing stages connect.
LENS therefore links templates through shared fields and counts their observed
transitions, including transitions among records carrying the same identifier.
These operations, together with template and field extraction, are
deterministic and reuse the reviewed domain inputs without further model calls.

For example, capture C's DL\_GTP\_START template exposes a tunnel identifier
but no user identifier. Another template exposes both, providing a bridge that
attributes tunnel records to the requested user. Observed transitions also
connect tunnel start and end events. These relationships identify the evidence
to select and the stages to relate, while the question's analysis convention
determines which records form a pair. A tunnel identifier establishes membership
in a shared tunnel rather than uniquely identifying a packet.
Appendix~\ref{app:ontology} gives the corresponding catalogue entries,
template contracts, and observed transition.

\subsection{Translation and evidence planning}
\label{sec:filter}
\label{sec:planner}
\label{sec:example}

\emph{Translation establishes the requested meaning.}
Both technical and natural-language questions pass through the Translator.
It compares the request with the catalogue's event descriptions and compatible
interval partners, selecting the events and their roles, the requested
statistic, user and bearer scope, and units. A latency request requires a start
and an end, whereas counting occurrences of one event requires a single event.
The choices are encoded as named fields in a JSON frame. If the request and
descriptions leave several candidate events, the Translator can report the
ambiguity. These choices make interpretation inspectable before execution.

For example, a request to count data packets followed through tunnel processing
for user~0 becomes a matched-count intent, with DL\_GTP\_START in the start
role, DL\_GTP\_END in the end role, and user~0 and data traffic as constraints.
The structured question passes these choices to the Planner, which applies
them to the capture's records.

\emph{Planning specifies how to obtain the evidence.}
The Planner resolves the structured question into a computation over actual
record forms. It receives candidate templates and their contracts, the user
and bearer constraints, and observed relationships. Its analysis plan names
relations that scan selected templates and operations that compose joins,
pairing, timestamp differences, and aggregates. These choices address the
failures illustrated in \S\ref{sec:hard}.

The Planner applies each constraint where the necessary information is
available. For a marker with several record forms, bearer attributes select
templates consistent with the question's scope. A user constraint can be
applied directly when the template carries the user field. Otherwise, the
ontology supplies a bridge carrying both that field and a shared identifier.
A semi-join restricts target records by distinct bridge keys without
inflating the count when keys repeat.

For the tunnel-processing question in capture C, the start template
\texttt{5GT0025} lacks a user field, so the Planner obtains user~0's tunnel
identifiers through bridge template \texttt{5GT0010}. The end template
\texttt{5GT0027} can be restricted directly. A shortened plan captures these choices:

\noindent\begin{minipage}{\linewidth}
\begin{lstlisting}[style=tap]
relations:  starts = scan 5GT0025
            bridge = scan 5GT0010 where ue = 0
            ends   = scan 5GT0027 where ue = 0
operations: s      = semi_join(starts, bridge, on teid)
            pairs  = pair_nearest_after(s, ends, partition_by [],
                       order_by ts, consume_right_once false, unmatched discard)
            answer = aggregate(pairs, count)
\end{lstlisting}
\end{minipage}

Both event sets now contain evidence for the requested user. The data-traffic
rule retains endpoints that state no bearer, while the bridge is DRB-only.
The plan applies the pairing convention in \S\ref{sec:truth} and counts
starts with an eligible end. Latency plans aggregate paired timestamp differences.

\subsection{Checked execution and implementation}
\label{sec:validation}
\label{sec:executor}
\label{sec:implementation}

Validation checks that each proposed computation is well formed and refers
to available evidence. For a structured question, it checks catalogue
membership and compatibility between the statistic and event roles. For a
plan, it checks JSON structure, unique identifiers, dependency order, and a
defined result. It verifies referenced templates and predicate fields against
their contracts, and checks join keys, operators, aggregates, and units against
the supported vocabulary. Diagnostics identify the offending entry for the
relevant agent's single repair attempt. The agents can also return a structured
explanation of ambiguity or insufficient evidence.

The Executor realizes the accepted plan against the selected database view.
When the view exposes raw records, it uses sample lines to construct targeted
field extractions. With the full representation, it maps the same fields to
existing columns. DuckDB supplies string extraction, arithmetic, joins, and
aggregates~\citep{raasveldt2019duckdb}. In the worked example, an ordered
\texttt{ASOF JOIN} realizes nearest-eligible-end pairing after each input has
been restricted to its event and user. The database therefore carries out the
specified computation over the complete log trace while the model receives
only the results needed to continue.

The Executor issues read-only SQL, checks returned rows, and corrects errors
within its turn budget. If execution exposes a missing prerequisite, its
feedback permits one replan.

The ontology is indexed by events, templates, fields, and concepts, so each
stage receives the knowledge relevant to its task rather than the entire
graph. This selective access keeps the model's context focused on
interpretation or evidence assembly. The implementation uses Python and
DuckDB for offline construction and the Strands Agents
SDK~\citep{strands_sdk} for the online agents. Coding agents assisted this
implementation, as described in \S\ref{sec:ai-disclosure}. The evaluation
varies the execution view and use of translation and planning to test how
these choices affect accuracy and token use.

\section{Evaluation Setup}
\label{sec:eval}

We compare LENS with direct SQL access to test whether explicit knowledge
and planning help smaller models answer natural-language questions.
Paired technical and natural-language forms isolate the interpretation burden
for the same task and verified answer.

\subsection{Captures and benchmark}
\label{sec:testbed}

The three captures test whether the aggregate benefit recurs across
user populations, traffic distributions, and record mixtures under a common
software build and instrumentation. Our 5G standalone testbed uses
an srsRAN gNB with distributed and central units~\citep{srsran}, an Open5GS
core~\citep{open5gs}, a USRP X410 radio~\citep{usrp_x410}, and an Amarisoft
user-equipment emulator~\citep{amarisoft}. Downlink \texttt{iperf} traffic
travels over the air. Scout provides cross-layer instrumentation of
user-plane processing~\citep{scout}.

\begin{table}[htbp]
  \caption{Testbed (left) and capture summary (right). Each capture contributes
  100 tasks in both natural-language and technical question forms.
  Capture C contributes no latency-spread tasks.}
  \label{tab:captures}
  \centering
  \begin{lrbox}{\lenscapturetable}
  \begin{minipage}[c]{0.62\linewidth}
    \small
    \setlength{\tabcolsep}{3pt}
    \begin{tabularx}{\linewidth}{@{}Yrrr@{}}
      \toprule
      Capture & A & B & C \\
      \midrule
      Log lines & 1M & 1M & 1M \\
      Size (MB) & 134 & 132 & 134 \\
      Line templates & 90 & 109 & 72 \\
      DU contexts / queried UE labels & 4 / 4 & 10 / 5 & 8 / 8 \\
      Event / matched count & 25 / 25 & 25 / 25 & 34 / 33 \\
      Mean latency / spread & 25 / 25 & 25 / 25 & 33 / --- \\
      \bottomrule
    \end{tabularx}
  \end{minipage}
  \end{lrbox}
  \begin{minipage}[c]{0.36\linewidth}
    \centering
    \includegraphics[height=\dimexpr\ht\lenscapturetable+\dp\lenscapturetable\relax]{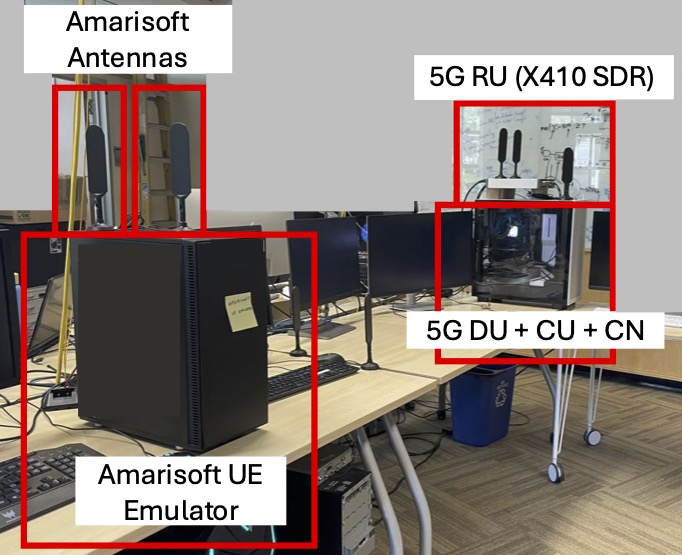}
  \end{minipage}\hfill
  \usebox{\lenscapturetable}
\end{table}

Each million-line capture in Table~\ref{tab:captures} records UE attachment and signalling followed
by a downlink \texttt{iperf} burst across six protocol layers. Capture A has
four UEs with data-radio-bearer (DRB) traffic and the most balanced traffic
distribution. Capture B has ten distributed-unit (DU) contexts, eight with
DRB traffic, and the most signalling activity and largest template
catalogue. Capture C has eight UEs with DRB traffic and the most uneven
traffic distribution. The busiest-to-quietest ratios of GTP completion counts
are 2.7, 9.5, and 25.0 in A, B, and C, respectively. The excerpts
end at the million-line limit, truncating the traffic burst.

\spacedrunin{Why these questions?}
We select four families that require exact counting or event pairing and
arithmetic, rather than a simple field lookup. Selection covers distinct
question templates in each capture's verified candidate pool before
repeating them, rotating users within templates. This provides varied
analytical work within 100 tasks per capture. Captures A and B contribute
25 tasks per family, while C contributes 34 event counts, 33 matched
counts, and 33 mean latencies. Its candidate pool has no latency-spread
tasks. We exclude zero-answer questions so that returning zero without
performing the requested computation cannot produce a correct answer.
Appendix~\ref{app:questions} describes the selection records and the
families outside this instrument.

\spacedrunin{Paired forms and answer verification.}
Each of the 300 tasks is expressed in both technical and natural-language
form, retaining its identifier, scope, requested quantity, and answer.
Thus the benchmark contains 600 question-form instances of the same 300
tasks. A separate language model produced the natural-language templates
from technical questions without access to LENS or its ontology. Capture C
reuses available paraphrase templates from the other captures.

An independent script recomputes candidate answers under the shared rule
in \S\ref{sec:truth}. Where both events expose sequence numbers, it also
checks matching restricted to numbers present at both ends. We retain
only tasks for which both computations agree with the stored answer,
so an unstated sequence restriction does not determine correctness.
Human verification covers the answers and both question forms, including
their intended equivalence.

\subsection{Variants}
\label{sec:variants}

The ablations vary the data representation and execution architecture to test
how explicit information, translation, and planning interact across model sizes
(Table~\ref{tab:variants}). All views project the same DuckDB table, retaining
the same records. Direct SQL access supports extraction, string operations,
arithmetic, joins, and aggregation even over raw lines.

\spacedrunin{A1--A3: direct access.}
A1 exposes raw lines, timestamps, template identifiers, and masked templates.
A2 adds parsed fields such as user and sequence number. A3 further adds semantic
attributes, including event identity, protocol layer, and bearer class. The
executor chooses its own queries, testing whether more explicit information
alone improves its decisions.

\spacedrunin{A4--A5: translation and planning.}
Both run the Translator and Planner before execution. A4 exposes the A1 view
to the executor, while A5 exposes the full A3 view. A1/A4 and A3/A5 therefore
compare translation and planning together on a fixed execution view. A4/A5
tests the richer execution representation within that pipeline.

\begin{table}[htbp]
  \caption{Variants share records and a SQL engine. A4 and A5 add
  ontology-guided translation and planning.}
  \label{tab:variants}
  \label{tab:views}
  \small
  \begin{tabularx}{\linewidth}{llY}
    \toprule
    Variant & Execution architecture & Information exposed to the executor \\
    \midrule
    A1 & Direct SQL access & Raw lines, timestamps, identifiers, masked templates \\
    A2 & Direct SQL access & A1 plus parsed fields \\
    A3 & Direct SQL access & A2 plus semantic attributes (full view) \\
    A4 & Translator, Planner, Executor & A1 view, with a structured analysis plan \\
    A5 (LENS) & Translator, Planner, Executor & Full view, with a structured analysis plan \\
    \bottomrule
  \end{tabularx}
\end{table}

\subsection{Models and scoring}
\label{sec:models}
\label{sec:scoring}

We evaluate three open-weight models, granite-4.2-8b (8B parameters),
gemma-4-31b (31B), and gpt-oss (120B), and one frontier model, gpt-6.1-terra,
whose size is undisclosed. The open models span sizes an operator could
host on its own hardware, with the frontier model providing a reference
for more capable reasoning.

Runs use temperature zero and a 30-turn executor budget. A4/A5 additionally
allow 20 planner turns. Each SQL call has a 120-second limit. All 40
model--variant--form conditions include the same 100 tasks from each
capture, giving 300 tasks per condition.
Appendix~\ref{app:prompts} documents the prompt versions used in these runs.

An answer is correct if it matches the verified value: integers exactly,
and real numbers to three decimal places, or six significant figures for
large values such as variances. A question ending without an answer
counts as incorrect. Accuracy divides correct answers by all tasks in the
reported condition. The per-capture results use 100 tasks, while the pooled
results use 300. Since each capture contributes equally, pooled accuracy
also equals the average of the three capture accuracies. Family results
pool the available tasks: 84 event counts, 83 matched counts, 83 mean
latencies, and 50 latency spreads, with the last family drawn from A and B.

For paired comparisons, \emph{gained} counts tasks wrong in the first
variant and right in the second, and \emph{lost} counts the reverse. We
report the exact McNemar test on these counts over the 300 paired tasks.
Each condition has one execution per question, so the test compares the
variants on this benchmark rather than variability across repeated runs.

Token cost sums input and output over all model calls for a question,
including the Translator and Planner calls in A4/A5. Mean tokens per
question measures the work of all attempts. Tokens per correct answer
divides total tokens by the number of correct answers, charging unsuccessful
attempts to the useful answers produced. Across-capture cost uses the sum
of tokens divided by the sum of correct answers, preserving this meaning
even when the captures have different success rates. Outcome counts pool
both forms: 600 question-form instances per model and variant.

\section{Results}
\label{sec:results}

We first ask whether LENS improves accuracy and whether that improvement
holds on each capture. We then use the combined evidence to examine the
roles of representation, question wording, analytical operations, and
token cost. These comparisons connect the end-to-end benefit to the
reasoning choices that the system makes explicit.

\begin{figure}[htbp]
  \centering
  \includegraphics[width=\linewidth]{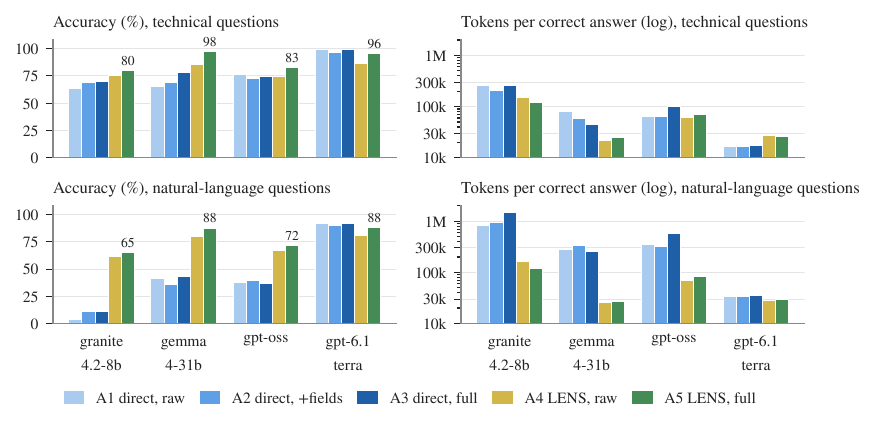}
  \caption{Accuracy (left) and tokens per correct answer (right, log scale),
  aggregated across the three captures with 300 tasks per condition.
  Technical questions appear above natural-language questions. Blue bars use
  direct SQL access, while yellow and green add translation and planning.
  LENS improves all open models on both forms. Appendix~\ref{app:families}
  gives the exact values.}
  \Description{Grouped bar charts for granite-4.2-8b, gemma-4-31b, gpt-oss
  and gpt-6.1-terra, with variants A1 through A5. All open models improve
  accuracy from A1 to A5 on both question forms.}
  \label{fig:ladder}
\end{figure}

\spacedrunin{Does LENS improve accuracy, and for which models?}
\label{sec:res-pipeline}
LENS improves all three open models on both question forms, with the
largest gains on natural-language questions (Figure~\ref{fig:ladder}).
Averaged across the three captures, Gemma's natural-language accuracy
rises from 41.3\% with direct SQL over raw records (A1) to 87.7\% with
the complete pipeline (A5). Its technical accuracy rises from 65.7\% to
97.7\%. The frontier model instead performs better with direct access:
its technical and natural-language accuracies fall from 99.3\% and 92.0\%
to 96.0\% and 88.3\% under A5. The complete pipeline therefore provides
its strongest benefit to the open models, bringing Gemma's technical
accuracy close to the frontier model's direct-access result.

The gains also hold in paired comparisons of the same tasks
(Table~\ref{tab:paired}). Gemma gains 147 correct natural-language answers
while losing eight, and gains 97 technical answers while losing one.
The paired gains are significant for all three open models on both forms.
This aggregate result raises the next question: does the benefit recur
on each capture, or is it driven by one recording?

\begin{table}[htbp]
  \caption{Paired comparisons across three captures (300 tasks per row).
  Gained counts tasks changing from wrong to right, and lost counts the
  reverse. The $p$-values use the exact McNemar test.}
  \label{tab:paired}
  \small
  \begin{tabular}{llrrrcrrr}
  \toprule
  & & \multicolumn{3}{c}{A1 $\to$ A5} & & \multicolumn{3}{c}{A4 $\to$ A5} \\
  \cmidrule{3-5}\cmidrule{7-9}
  Model & Questions & Gained & Lost & $p$ & & Gained & Lost & $p$ \\
  \midrule
  granite-4.2-8b & Technical & 74 & 26 & $<$0.001 &  & 46 & 33 & 0.18 \\
   & Natural & 185 & 2 & $<$0.001 &  & 37 & 27 & 0.26 \\
  gemma-4-31b & Technical & 97 & 1 & $<$0.001 &  & 38 & 2 & $<$0.001 \\
   & Natural & 147 & 8 & $<$0.001 &  & 23 & 1 & $<$0.001 \\
  gpt-oss & Technical & 38 & 19 & 0.02 &  & 48 & 23 & 0.004 \\
   & Natural & 116 & 15 & $<$0.001 &  & 40 & 25 & 0.08 \\
  \midrule
  gpt-6.1-terra & Technical & 0 & 10 & 0.002 &  & 36 & 7 & $<$0.001 \\
   & Natural & 5 & 16 & 0.03 &  & 34 & 11 & $<$0.001 \\
  \bottomrule
\end{tabular}

\end{table}

\begin{figure}[htbp]
  \centering
  \includegraphics[width=\linewidth]{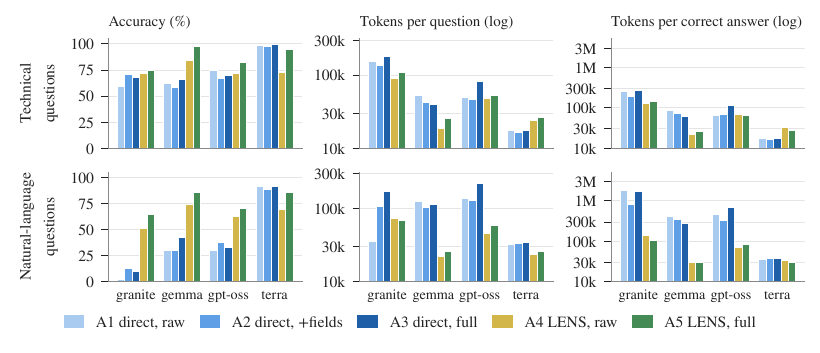}
  \caption{Capture A: accuracy (left), tokens per question (centre), and
  tokens per correct answer (right), with technical questions above
  natural-language questions. Each bar covers 100 tasks. Token axes use
  common log scales across Figures~\ref{fig:capture-a}--\ref{fig:capture-c}.
  LENS improves every open model's accuracy on both forms.}
  \Description{Six grouped bar charts for capture A, with bars A1 through
  A5 for granite-4.2-8b, gemma-4-31b, gpt-oss and gpt-6.1-terra. A5 is
  more accurate than A1 for every open model on both question forms.}
  \label{fig:capture-a}
\end{figure}

\begin{figure}[htbp]
  \centering
  \includegraphics[width=\linewidth]{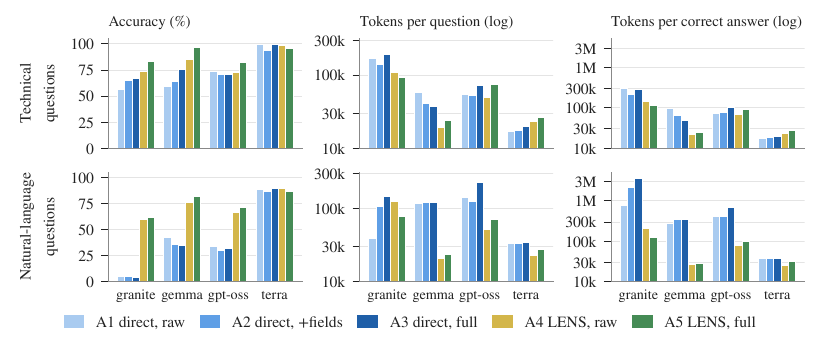}
  \caption{Capture B: accuracy, tokens per question, and tokens per correct
  answer, using the arrangement and scales of Figure~\ref{fig:capture-a}
  (100 tasks per form). The open-model accuracy gains persist, while
  Granite's natural-language A3 cost reaches 3.7M tokens per correct answer.}
  \Description{Six grouped bar charts for capture B, with bars A1 through
  A5 for each model. Granite's natural-language A3 cost reaches 3.7 million
  tokens per correct answer.}
  \label{fig:capture-b}
\end{figure}

\begin{figure}[htbp]
  \centering
  \includegraphics[width=\linewidth]{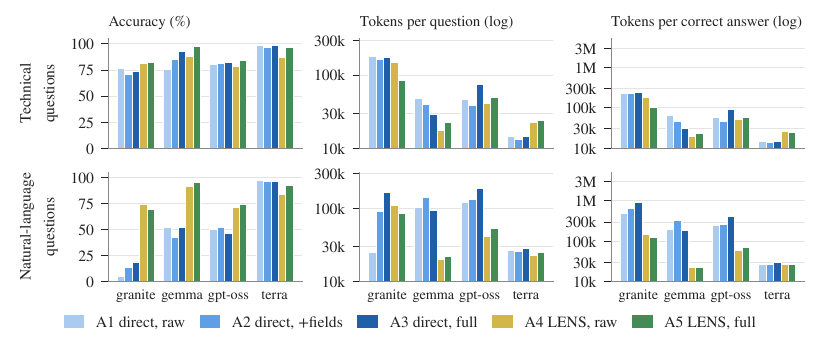}
  \caption{Capture C: accuracy, tokens per question, and tokens per correct
  answer, using the arrangement and scales of Figure~\ref{fig:capture-a}
  (100 tasks per form). C has no latency-spread tasks. Its higher direct-access
  accuracy still leaves room for LENS to improve the open models.}
  \Description{Six grouped bar charts for capture C, with bars A1 through
  A5 for each model. LENS improves each open model on both forms. Direct-access
  technical accuracy is higher than on captures A and B for the open models.}
  \label{fig:capture-c}
\end{figure}

\spacedrunin{Does the improvement hold on each capture?}
\label{sec:res-captures}
The open-model accuracy improvement holds on every capture and both
question forms: A5 exceeds A1 in all 18 comparisons
(Figures~\ref{fig:capture-a}--\ref{fig:capture-c}). The frontier model is
more accurate with direct access in all six of its capture/form
comparisons. Gemma's A5 technical accuracy is 98\%, 97\%, and 98\% on
captures A, B, and C, while its natural-language accuracy is 86\%, 82\%,
and 95\%. Thus the overall result persists across captures even though
the accuracy reached on a particular wording form varies.

Capture C gives every open model its highest direct-access accuracy on
technical questions, and Gemma and GPT-OSS theirs on natural-language
questions. Gemma's A1 accuracy there is 76\% and 52\% on the two forms,
compared with 62\% and 30\% on capture A. LENS still raises C's values
to 98\% and 95\%. The captures differ in traffic balance and template
inventory (\S\ref{sec:testbed}), and their selected questions also differ.
In particular, C has no latency-spread tasks. These results establish
consistency across the evaluated captures while preserving those
workload differences in the comparison.

We next examine representation, wording, analytical operations, and token
efficiency using results aggregated across the three captures. Each
model--variant--form condition includes the same 100 tasks from each
capture, allowing the subsequent comparisons to hold the workload fixed.

\spacedrunin{How do richer data and translation/planning work together?}
\label{sec:res-view}
Richer data improves accuracy most consistently when it supports explicit
translation and planning. The direct-access variants first test whether
representation alone suffices (Figure~\ref{fig:ladder}). Across A1--A3,
Gemma's technical accuracy rises from 65.7\% to 69.0\% to 78.3\%, and
Granite's from 64.0\% to 69.0\% to 69.7\%. GPT-OSS instead scores
76.3\%, 73.0\%, and 74.3\%. On natural-language questions, Gemma scores
41.3\%, 36.0\%, and 43.0\%, while GPT-OSS scores 38.0\%, 40.0\%, and
37.0\%. These mixed effects show that exposing more information does not
by itself ensure that the model selects and combines it correctly.

The additional information can also increase the cost of obtaining a
correct answer. Granite's natural-language A3 accuracy is 10.7\%, while its tokens per correct answer reach 1.51M, compared with
832k under A1. GPT-OSS's corresponding cost rises from 354k to 573k
(Table~\ref{tab:cost}). Thus a richer execution view can make fields easier
to access without making the model's exploration more productive. We next
test whether translation and planning make these fields more useful.

\label{sec:res-direct}
Adding translation and planning on a fixed execution view provides a
clearer improvement. With the full view, A3 to A5 raises natural-language
accuracy from 10.7\% to 65.0\% for Granite, 43.0\% to 87.7\% for Gemma,
and 37.0\% to 71.7\% for GPT-OSS, and also improves all three models on
technical questions. With the raw view, A1 to A4 raises Gemma from 65.7\%
to 85.7\% on technical questions and from 41.3\% to 80.3\% on
natural-language questions. These comparisons measure the combined
translation/planning pipeline, which specifies event meanings and the
required evidence before the Executor constructs its queries.

Once this pipeline is present, richer execution data improves every
model on both forms. A4 and A5 use the same Translator and Planner,
while A5 supplies the full database view. The technical accuracy gain is
12.0 percentage points for Gemma, 8.3 for GPT-OSS, 4.3 for Granite, and
9.7 for the frontier model. Paired differences are significant for Gemma
and the frontier model on both forms, and for GPT-OSS on technical
questions (Table~\ref{tab:paired}). The two design choices therefore
complement each other: the plan identifies the evidence and computation,
and the richer view makes that evidence directly available to execution.

\label{sec:losses}
The A4--A5 outcome breakdown shows where this last gain comes from
(Table~\ref{tab:losses}, Appendix~\ref{app:families}). Across 600
question-form instances, wrong answers fall for every model, including
73 to 23 for Gemma and 117 to 74 for GPT-OSS. Completion changes are
mixed: Gemma's unanswered count falls from 29 to 21, GPT-OSS's rises
from 60 to 63, and Granite's remains 119. Richer execution data mainly
improves the correctness of produced answers, while failures to complete
an analysis remain a separate source of error.

\begin{figure}[htbp]
  \centering
  \includegraphics[width=\linewidth]{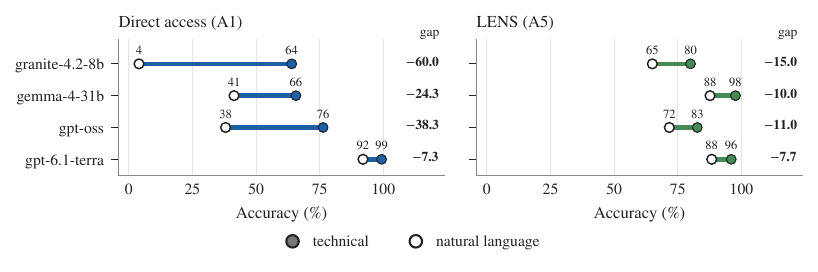}
  \caption{Technical (filled) and natural-language (open) accuracy with
  direct access (A1, left) and LENS (A5, right), averaged across the three
  captures. Row annotations give the percentage-point gap. LENS narrows
  open-model gaps to 10--15 points over the same 300 paired tasks.}
  \Description{Two dumbbell charts with one row per model. Direct-access
  gaps are 60.0 points for Granite, 24.3 for Gemma, 38.3 for GPT-OSS and
  7.3 for the frontier model. LENS gaps are 15.0, 10.0, 11.0 and 7.7.}
  \label{fig:gap}
\end{figure}

\spacedrunin{How much of the natural-language accuracy gap does LENS close?}
\label{sec:res-natural}
LENS substantially narrows, but does not eliminate, the wording gap for
the open models (Figure~\ref{fig:gap}). Across the three captures, the
technical--natural-language gap falls from 60.0 to 15.0 percentage points
for Granite, 24.3 to 10.0 for Gemma, and 38.3 to 11.0 for GPT-OSS. The
frontier model's gap remains similar, at 7.3 points with direct access and
7.7 with LENS. Natural-language questions remain harder in all 20
model--variant pairs, despite sharing the technical forms' tasks and answers.

These gains are consistent with the ontology's interpretation role.
It gives the Translator event descriptions against which to interpret an
operator's request, after which both question forms follow the same
planning procedure. Making the interpretation explicit reduces the
need to discover the intended event through database exploration.
The remaining gap shows that functional wording continues to demand
reasoning beyond the evidence selection required by both forms.

\begin{figure}[htbp]
  \centering
  \includegraphics[width=\linewidth]{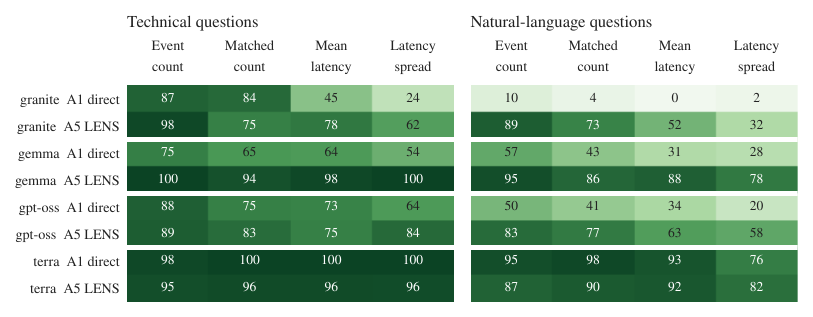}
  \caption{Accuracy by family for direct access (A1) and LENS (A5), pooled
  across available tasks from the three captures. Technical questions are
  on the left and natural-language questions on the right. Family sizes
  are 84 event counts, 83 matched counts, 83 mean latencies, and 50 latency
  spreads, with spread tasks drawn from A/B only. Darker cells indicate
  higher accuracy. Smaller models benefit substantially from LENS.}
  \Description{Two heatmaps with four models and two variants per model.
  Columns show event count, matched count, mean latency and latency spread.
  LENS improves every natural-language family for each open model.}
  \label{fig:families}
\end{figure}

\spacedrunin{Which analytical operations benefit most?}
\label{sec:res-families}
Technical latency computations show substantial gains for Granite and
Gemma, while natural-language benefits extend across all four families
for the open models (Figure~\ref{fig:families}). Granite's technical
mean-latency accuracy rises from 45\% to 78\%, and its latency-spread
accuracy from 24\% to 62\%. Gemma improves from 64\% to 98\% and from
54\% to 100\%, respectively. These operations require the event selection,
user attribution, and explicit pairing rule described in
\S\ref{sec:hard}, followed by aggregation of the timestamp differences.

The benefit depends on both the model and the operation. GPT-OSS improves
only from 73\% to 75\% on technical mean latency, but from 64\% to 84\%
on latency spread and from 75\% to 83\% on matched counts. Granite's
technical matched-count accuracy instead declines from 84\% to 75\%.
The natural-language improvements across families indicate a broader
benefit than arithmetic alone: selecting the intended events and their
records also improves counting. The strongest gains arise where the
smaller models must combine interpretation with structured computation.

\begin{figure}[htbp]
  \centering
  \includegraphics[width=\linewidth]{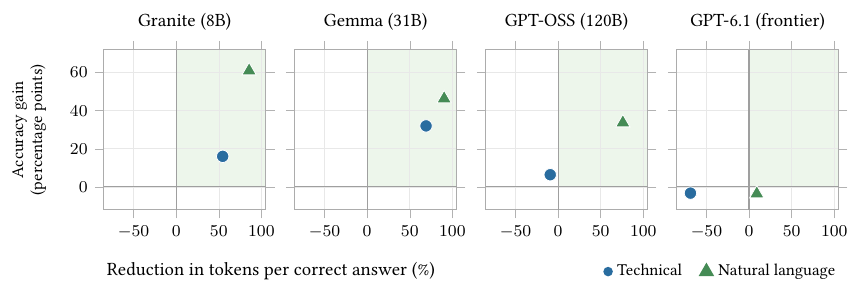}
  \caption{Joint accuracy and cost changes from direct access (A1) to
  LENS (A5), aggregated across the three captures. Each panel shows one
  model. Granite and Gemma achieve higher accuracy and fewer tokens per
  correct answer on both forms, placing them in the green regions. Cost
  includes all agent calls and unsuccessful attempts. GPT-OSS gains less,
  while the frontier model loses accuracy, suggesting that LENS's structure
  may constrain its freedom to reason.}
  \Description{Four panels in a single row show changes in accuracy and tokens per correct
  answer, with separate points for technical and natural-language questions
  and identical axes. Granite and Gemma gain
  accuracy and reduce tokens per correct answer on both forms. GPT-OSS does
  so on natural-language questions but increases technical-question cost.
  The frontier model loses accuracy on both forms, increases technical-question
  cost, and slightly reduces natural-language-question cost.}
  \label{fig:tradeoff}
\end{figure}

\spacedrunin{Does LENS improve both accuracy and token efficiency?}
\label{sec:res-cost}
Granite and Gemma improve both accuracy and tokens per correct answer
on both forms, while GPT-OSS and the frontier model show mixed trade-offs
(Figure~\ref{fig:tradeoff}). The comparison aggregates all three captures
and includes the additional Translator and Planner calls. Gemma's tokens
per correct answer fall from 280k to 27k on natural-language questions
and from 81k to 25k on technical questions. Granite's corresponding costs
fall from 832k to 120k and from 262k to 119k. For these smaller models,
the extra reasoning stages more than pay for themselves in successful
answers per token spent.

Tokens per correct answer also accounts for the cost of failed attempts.
Granite's natural-language tokens per question rise from 33k to 78k,
while its accuracy rises from 4.0\% to 65.0\%. The cost per correct
answer falls because many more attempts succeed. The per-capture plots
(Figures~\ref{fig:capture-a}--\ref{fig:capture-c}) show why both measures
are useful: Granite's natural-language A1 attempts
cost only 25k--39k tokens each because most end without an answer, but
498k--1.78M tokens per correct answer. In contrast, LENS lowers Gemma's
per-question cost on every capture, from 49k--59k to 22k--25k on technical
questions and from 105k--124k to 22k--26k on natural-language questions.

GPT-OSS's technical accuracy improves at a higher cost per correct answer,
71k instead of 65k. On natural-language questions, both measures improve,
with tokens per correct answer falling from 354k to 85k. For the frontier
model, technical direct access is both more accurate and cheaper, at 16k
rather than 27k tokens per correct answer. Its natural-language A5 cost is
slightly lower, 30k rather than 33k, but accuracy also falls. Together,
these results locate the strongest joint benefit in the smaller models:
explicit interpretation and evidence planning improve how effectively
they turn log records into correct analytical answers.

\section{Scope}
\label{sec:claims}

The three captures share one testbed, software build, and instrumentation.
Their questions cover four analytical families about one user at a time,
with one technical and one natural-language form per task. Each condition
uses one run at temperature zero. The paired comparisons therefore describe
differences across the fixed benchmark questions. The experiments use an
Amarisoft UE emulator and generated downlink \texttt{iperf} traffic in the
controlled testbed of \S\ref{sec:testbed}.

All three captures reuse the reviewed domain inputs. A new implementation
requires reviewing event meanings and identifier relationships before
constructing its ontology.

\section{Related Work}
\label{sec:related}

\paragraph{Log parsing and log question answering.}
Drain extracts templates with a fixed-depth tree, while DivLog uses
in-context examples to identify templates and fields~\citep{drain2017,divlog2024}. Such representations also support other
analytical tasks, including DeepLog's detection of anomalous event
sequences~\citep{deeplog2017}. Retrieval addresses the complementary problem
of finding relevant evidence in a large corpus~\citep{rag2020}. LogQA retrieves
records and extracts answers from them, RAGLog retrieves examples to support
anomaly detection, and 5G log pruning reduces the text presented to a
model~\citep{logqa2023,raglog2023,logpruning5g}. LENS specifies how records must be combined:
carrying a user restriction across layers, pairing starts with ends, and
computing an aggregate over the complete log trace.

\paragraph{Text-to-SQL and program-aided reasoning.}
Spider benchmarks complex questions across relational schemas,
while schema linking and constrained decoding connect words to columns and
admissible SQL~\citep{yu2018spider,wang2020ratsql,scholak2021picard}.
Decomposition makes intermediate decisions explicit, as in DIN-SQL's
question-to-query stages~\citep{dinsql2023}. Program-aided approaches extend
this separation of interpretation from computation: BINDER and PAL express
reasoning through programs, while MRKL and ReAct organize access to external
knowledge and tools~\citep{binder2023,pal2023,mrkl2022,react2023}. For log analytics, evidence meaning and availability must be established
before choosing the computation.

LogNLQ is particularly close to this setting. It induces template-specific
relational tables, gives templates and columns semantic descriptions, and
retrieves relevant schemas for SQL generation, including cross-template
joins~\citep{wang2026lognlq}. LENS makes two intermediate decisions explicit:
the interpretation of the operator's request and a plan for assembling its
evidence. The plan identifies where user and bearer restrictions apply,
which records bridge missing identifiers, and how events are paired before
aggregation. This structure permits checks on the selected evidence and
operations before the Executor generates SQL.

\paragraph{Behavioural models and ontologies.}
Execution records and domain knowledge provide complementary information
about a system. Synoptic, Perracotta, and process mining recover behavioural
structure from event sequences~\citep{synoptic2011,perracotta2006,processmining2016},
and PHOENIX recovers protocol state machines from 5G
logs~\citep{phoenix5g}. Ontologies make concepts and relationships explicit,
providing a basis for combining knowledge with learned
components~\citep{noy2001ontology,hogan2021knowledgegraphs,garcez2020neurosymbolic}.
LENS combines reviewed event meanings with relationships observed in the
capture. The former connect a request to implementation events, while the
latter help locate and relate their evidence. Its plan applies the requested
pairing and aggregation rules to the selected records.

\paragraph{5G observability.}
Cross-layer telemetry connects protocol operation to the evidence needed
for network analysis. Scout supplies per-user, per-packet observations
across the gNB stack~\citep{scout}. TeleLogs organizes annotated 5G
troubleshooting problems to evaluate root-cause reasoning~\citep{sana2025telelogs},
while knowledge-graph retrieval exposes standards and technical documents
to language models~\citep{yuan2026telecomkgrag}. PRISM correlates mobile-core
logs, metrics, and configuration through an ontology-driven temporal
knowledge graph~\citep{samarakoon2026prism}. LENS uses explicit interpretation
and planning to support exact counts, event matching, and numerical aggregates
over gNB log traces with smaller open-weight models.

\section{Conclusion}
\label{sec:conclusion}

LENS connects operator questions to log evidence through an ontology and
an explicit computation plan. The ontology supports both interpretation of
event meanings and assembly of records whose relationships determine the
answer. Across three 5G captures, the complete pipeline improves all three
open models over direct SQL access to raw records on both question forms.
Gemma reaches 87.7\% natural-language accuracy while reducing tokens per
correct answer from 280k to 27k. The GPT-6.1 frontier model remains more
accurate with direct SQL access. These results identify the value of explicit
knowledge and planning for analytics with smaller, locally hostable models.

\spacedrunin{Ethics:}
This work does not raise any ethical issues.

\spacedrunin{Artifact availability.}
The released artifact~\citep{lens_osf_artifact} includes the code, capture
and question manifests, questions with checked answers, agent prompts,
ontology inputs, and processed results. The code is also available at
\url{https://anonymous.4open.science/r/LENS-CoNEXT27/}.

\section{AI Disclosure}
\label{sec:ai-disclosure}

Coding agents were used to develop the LENS neuro-symbolic agent, set up
experiments, and assist with diagrams and visualization scripts. Language
models also assisted preparation of domain inputs and generation of
natural-language question forms, as described in
\S\ref{sec:ontology} and \S\ref{sec:eval}. Humans verified the answers and
both question forms. Coding agents helped copy edit the paper. The authors
remain responsible for all results and the content of this paper.

\label{budget:main-end}

\clearpage
\bibliographystyle{ACM-Reference-Format}
\bibliography{refs}


\begin{thebibliography}{38}


\ifx \showCODEN    \undefined \def \showCODEN     #1{\unskip}     \fi
\ifx \showISBNx    \undefined \def \showISBNx     #1{\unskip}     \fi
\ifx \showISBNxiii \undefined \def \showISBNxiii  #1{\unskip}     \fi
\ifx \showISSN     \undefined \def \showISSN      #1{\unskip}     \fi
\ifx \showLCCN     \undefined \def \showLCCN      #1{\unskip}     \fi
\ifx \shownote     \undefined \def \shownote      #1{#1}          \fi
\ifx \showarticletitle \undefined \def \showarticletitle #1{#1}   \fi
\ifx \showURL      \undefined \def \showURL       {\relax}        \fi
\providecommand\bibfield[2]{#2}
\providecommand\bibinfo[2]{#2}
\providecommand\natexlab[1]{#1}
\providecommand\showeprint[2][]{arXiv:#2}

\bibitem[{3GPP}(2023)]%
        {3gpp38323}
\bibfield{author}{\bibinfo{person}{{3GPP}}.} \bibinfo{year}{2023}\natexlab{}.
\newblock \bibinfo{booktitle}{\emph{{NR; Packet Data Convergence Protocol
  (PDCP) specification}}}.
\newblock \bibinfo{type}{Technical Specification} TS 38.323.
  \bibinfo{institution}{3rd Generation Partnership Project (3GPP)}.
\newblock
\shownote{Version 17.5.0, Release 17}.
\newblock


\bibitem[{3GPP}(2024)]%
        {3gpp38322}
\bibfield{author}{\bibinfo{person}{{3GPP}}.} \bibinfo{year}{2024}\natexlab{}.
\newblock \bibinfo{booktitle}{\emph{{NR; Radio Link Control (RLC) protocol
  specification}}}.
\newblock \bibinfo{type}{Technical Specification} TS 38.322.
  \bibinfo{institution}{3rd Generation Partnership Project (3GPP)}.
\newblock
\shownote{Version 17.4.0, Release 17}.
\newblock


\bibitem[{3GPP}(2025)]%
        {3gpp29281}
\bibfield{author}{\bibinfo{person}{{3GPP}}.} \bibinfo{year}{2025}\natexlab{}.
\newblock \bibinfo{booktitle}{\emph{{General Packet Radio System (GPRS)
  Tunnelling Protocol User Plane (GTPv1-U)}}}.
\newblock \bibinfo{type}{Technical Specification} TS 29.281.
  \bibinfo{institution}{3rd Generation Partnership Project (3GPP)}.
\newblock
\shownote{Version 17.5.0, Release 17}.
\newblock


\bibitem[{3GPP}(2026)]%
        {3gpp38321}
\bibfield{author}{\bibinfo{person}{{3GPP}}.} \bibinfo{year}{2026}\natexlab{}.
\newblock \bibinfo{booktitle}{\emph{{NR; Medium Access Control (MAC) protocol
  specification}}}.
\newblock \bibinfo{type}{Technical Specification} TS 38.321.
  \bibinfo{institution}{3rd Generation Partnership Project (3GPP)}.
\newblock
\shownote{Version 17.15.0, Release 17}.
\newblock


\bibitem[{Amarisoft}(nd)]%
        {amarisoft}
\bibfield{author}{\bibinfo{person}{{Amarisoft}}.}
  \bibinfo{year}{n.d}\natexlab{}.
\newblock \bibinfo{title}{{AMARI UE Simbox} Series}.
\newblock \bibinfo{howpublished}{Product website}.
\newblock
\shownote{Accessed 2026-09-03}.
\newblock
\urldef\tempurl%
\url{https://amarisoft.com/test-and-measurement/network-testing/network-products}
\showURL{%
\tempurl}


\bibitem[{Anonymous Authors}(2026)]%
        {lens_osf_artifact}
\bibfield{author}{\bibinfo{person}{{Anonymous Authors}}.}
  \bibinfo{year}{2026}\natexlab{}.
\newblock \bibinfo{title}{{LENS} Anonymized {5G} Artifact}.
\newblock \bibinfo{howpublished}{Open Science Framework artifact}.
\newblock
\shownote{Accessed 2026-09-03}.
\newblock
\urldef\tempurl%
\url{https://osf.io/9aqr5/overview?view_only=321a4cb4889045599ae05ba9465404ee}
\showURL{%
\tempurl}


\bibitem[Beschastnikh et~al\mbox{.}(2011)]%
        {synoptic2011}
\bibfield{author}{\bibinfo{person}{Ivan Beschastnikh}, \bibinfo{person}{Yuriy
  Brun}, \bibinfo{person}{Sigurd Schneider}, \bibinfo{person}{Michael Sloan},
  {and} \bibinfo{person}{Michael~D. Ernst}.} \bibinfo{year}{2011}\natexlab{}.
\newblock \showarticletitle{Leveraging Existing Instrumentation to
  Automatically Infer Invariant-Constrained Models}. In
  \bibinfo{booktitle}{\emph{Proceedings of the 19th {ACM} {SIGSOFT} Symposium
  and the 13th European Conference on Foundations of Software Engineering}}.
  \bibinfo{publisher}{Association for Computing Machinery},
  \bibinfo{address}{Szeged, Hungary}, \bibinfo{pages}{267--277}.
\newblock


\bibitem[Cheng et~al\mbox{.}(2023)]%
        {binder2023}
\bibfield{author}{\bibinfo{person}{Zhoujun Cheng}, \bibinfo{person}{Tianbao
  Xie}, \bibinfo{person}{Peng Shi}, \bibinfo{person}{Chengzu Li},
  \bibinfo{person}{Rahul Nadkarni}, \bibinfo{person}{Yushi Hu},
  \bibinfo{person}{Caiming Xiong}, \bibinfo{person}{Dragomir Radev},
  \bibinfo{person}{Mari Ostendorf}, \bibinfo{person}{Luke Zettlemoyer},
  \bibinfo{person}{Noah~A. Smith}, {and} \bibinfo{person}{Tao Yu}.}
  \bibinfo{year}{2023}\natexlab{}.
\newblock \showarticletitle{Binding Language Models in Symbolic Languages}. In
  \bibinfo{booktitle}{\emph{International Conference on Learning
  Representations ({ICLR})}}.
\newblock


\bibitem[Du et~al\mbox{.}(2017)]%
        {deeplog2017}
\bibfield{author}{\bibinfo{person}{Min Du}, \bibinfo{person}{Feifei Li},
  \bibinfo{person}{Guineng Zheng}, {and} \bibinfo{person}{Vivek Srikumar}.}
  \bibinfo{year}{2017}\natexlab{}.
\newblock \showarticletitle{{DeepLog}: Anomaly Detection and Diagnosis from
  System Logs through Deep Learning}. In \bibinfo{booktitle}{\emph{Proceedings
  of the 2017 ACM SIGSAC Conference on Computer and Communications Security}}.
  \bibinfo{publisher}{Association for Computing Machinery},
  \bibinfo{address}{New York, NY, USA}, \bibinfo{pages}{1285--1298}.
\newblock


\bibitem[{Ettus Research}(nd)]%
        {usrp_x410}
\bibfield{author}{\bibinfo{person}{{Ettus Research}}.}
  \bibinfo{year}{n.d}\natexlab{}.
\newblock \bibinfo{title}{{USRP} {X410} Software-Defined Radio}.
\newblock \bibinfo{howpublished}{Product website}.
\newblock
\shownote{Accessed 2026-09-03}.
\newblock
\urldef\tempurl%
\url{https://www.ettus.com/all-products/usrp-x410/}
\showURL{%
\tempurl}


\bibitem[Gao et~al\mbox{.}(2023)]%
        {pal2023}
\bibfield{author}{\bibinfo{person}{Luyu Gao}, \bibinfo{person}{Aman Madaan},
  \bibinfo{person}{Shuyan Zhou}, \bibinfo{person}{Uri Alon},
  \bibinfo{person}{Pengfei Liu}, \bibinfo{person}{Yiming Yang},
  \bibinfo{person}{Jamie Callan}, {and} \bibinfo{person}{Graham Neubig}.}
  \bibinfo{year}{2023}\natexlab{}.
\newblock \showarticletitle{{PAL}: Program-Aided Language Models}. In
  \bibinfo{booktitle}{\emph{Proceedings of the 40th International Conference on
  Machine Learning (ICML)}} \emph{(\bibinfo{series}{Proceedings of Machine
  Learning Research}, Vol.~\bibinfo{volume}{202})}. \bibinfo{publisher}{PMLR},
  \bibinfo{address}{Honolulu, Hawaii, USA}, \bibinfo{pages}{10764--10799}.
\newblock


\bibitem[Garcez and Lamb(2023)]%
        {garcez2020neurosymbolic}
\bibfield{author}{\bibinfo{person}{Artur~d'Avila Garcez} {and}
  \bibinfo{person}{Lu{\'i}s~C. Lamb}.} \bibinfo{year}{2023}\natexlab{}.
\newblock \showarticletitle{Neurosymbolic {AI}: The 3rd Wave}.
\newblock \bibinfo{journal}{\emph{Artificial Intelligence Review}}
  \bibinfo{volume}{56}, \bibinfo{number}{11} (\bibinfo{year}{2023}),
  \bibinfo{pages}{12387--12406}.
\newblock


\bibitem[He et~al\mbox{.}(2017)]%
        {drain2017}
\bibfield{author}{\bibinfo{person}{Pinjia He}, \bibinfo{person}{Jieming Zhu},
  \bibinfo{person}{Zibin Zheng}, {and} \bibinfo{person}{Michael~R. Lyu}.}
  \bibinfo{year}{2017}\natexlab{}.
\newblock \showarticletitle{Drain: An Online Log Parsing Approach with Fixed
  Depth Tree}. In \bibinfo{booktitle}{\emph{Proceedings of the 2017 IEEE
  International Conference on Web Services (ICWS)}}. \bibinfo{publisher}{IEEE},
  \bibinfo{pages}{33--40}.
\newblock


\bibitem[Hogan et~al\mbox{.}(2021)]%
        {hogan2021knowledgegraphs}
\bibfield{author}{\bibinfo{person}{Aidan Hogan}, \bibinfo{person}{Eva
  Blomqvist}, \bibinfo{person}{Michael Cochez}, \bibinfo{person}{Claudia
  d'Amato}, \bibinfo{person}{Gerard de Melo}, \bibinfo{person}{Claudio
  Guti{\'e}rrez}, \bibinfo{person}{Sabrina Kirrane},
  \bibinfo{person}{Jos{\'e}~Emilio Labra~Gayo}, \bibinfo{person}{Roberto
  Navigli}, \bibinfo{person}{Sebastian Neumaier}, \bibinfo{person}{Axel-Cyrille
  Ngonga~Ngomo}, \bibinfo{person}{Axel Polleres}, \bibinfo{person}{Sabbir~M.
  Rashid}, \bibinfo{person}{Anisa Rula}, \bibinfo{person}{Lukas Schmelzeisen},
  \bibinfo{person}{Juan~F. Sequeda}, \bibinfo{person}{Steffen Staab}, {and}
  \bibinfo{person}{Antoine Zimmermann}.} \bibinfo{year}{2021}\natexlab{}.
\newblock \showarticletitle{Knowledge Graphs}.
\newblock \bibinfo{journal}{\emph{Comput. Surveys}} \bibinfo{volume}{54},
  \bibinfo{number}{4}, Article \bibinfo{articleno}{71} (\bibinfo{year}{2021}),
  \bibinfo{numpages}{37}~pages.
\newblock


\bibitem[Huang et~al\mbox{.}(2023)]%
        {logqa2023}
\bibfield{author}{\bibinfo{person}{Shaohan Huang}, \bibinfo{person}{Yi Liu},
  \bibinfo{person}{Carol~J. Fung}, \bibinfo{person}{Jiaxing Qi},
  \bibinfo{person}{Hailong Yang}, {and} \bibinfo{person}{Zhongzhi Luan}.}
  \bibinfo{year}{2023}\natexlab{}.
\newblock \bibinfo{title}{{LogQA}: Question Answering in Unstructured Logs}.
\newblock \bibinfo{howpublished}{arXiv preprint arXiv:2303.11715}.
\newblock


\bibitem[Karpas et~al\mbox{.}(2022)]%
        {mrkl2022}
\bibfield{author}{\bibinfo{person}{Ehud Karpas}, \bibinfo{person}{Omri Abend},
  \bibinfo{person}{Yonatan Belinkov}, \bibinfo{person}{Barak Lenz},
  \bibinfo{person}{Opher Lieber}, \bibinfo{person}{Nir Ratner},
  \bibinfo{person}{Yoav Shoham}, \bibinfo{person}{Hofit Bata},
  \bibinfo{person}{Yoav Levine}, \bibinfo{person}{Kevin Leyton-Brown},
  \bibinfo{person}{Dor Muhlgay}, \bibinfo{person}{Noam Rozen},
  \bibinfo{person}{Erez Schwartz}, \bibinfo{person}{Gal Shachaf},
  \bibinfo{person}{Shai Shalev-Shwartz}, \bibinfo{person}{Amnon Shashua}, {and}
  \bibinfo{person}{Moshe Tennenholtz}.} \bibinfo{year}{2022}\natexlab{}.
\newblock \bibinfo{title}{{MRKL} Systems: A Modular, Neuro-Symbolic
  Architecture That Combines Large Language Models, External Knowledge Sources
  and Discrete Reasoning}.
\newblock \bibinfo{howpublished}{arXiv preprint arXiv:2205.00445}.
\newblock


\bibitem[Lewis et~al\mbox{.}(2020)]%
        {rag2020}
\bibfield{author}{\bibinfo{person}{Patrick Lewis}, \bibinfo{person}{Ethan
  Perez}, \bibinfo{person}{Aleksandra Piktus}, \bibinfo{person}{Fabio Petroni},
  \bibinfo{person}{Vladimir Karpukhin}, \bibinfo{person}{Naman Goyal},
  \bibinfo{person}{Heinrich K{\"u}ttler}, \bibinfo{person}{Mike Lewis},
  \bibinfo{person}{Wen tau Yih}, \bibinfo{person}{Tim Rockt{\"a}schel},
  \bibinfo{person}{Sebastian Riedel}, {and} \bibinfo{person}{Douwe Kiela}.}
  \bibinfo{year}{2020}\natexlab{}.
\newblock \showarticletitle{Retrieval-Augmented Generation for
  Knowledge-Intensive {NLP} Tasks}. In \bibinfo{booktitle}{\emph{Advances in
  Neural Information Processing Systems (NeurIPS)}}, Vol.~\bibinfo{volume}{33}.
  \bibinfo{pages}{9459--9474}.
\newblock


\bibitem[Mamaghani et~al\mbox{.}(2025)]%
        {logpruning5g}
\bibfield{author}{\bibinfo{person}{Ali Mamaghani}, \bibinfo{person}{Qingyuan
  Zheng}, \bibinfo{person}{Ushasi Ghosh}, \bibinfo{person}{Vicram Rajagopalan},
  \bibinfo{person}{Srinivas Shakkottai}, {and} \bibinfo{person}{Dinesh
  Bharadia}.} \bibinfo{year}{2025}\natexlab{}.
\newblock \showarticletitle{Log Pruning for Efficient {Q\&A} in {5G} Networks}.
  In \bibinfo{booktitle}{\emph{Proceedings of the 2nd {ACM} Workshop on Open
  and {AI} {RAN}}}. \bibinfo{publisher}{Association for Computing Machinery},
  \bibinfo{address}{New York, NY, USA}, \bibinfo{pages}{36--42}.
\newblock


\bibitem[Noy and McGuinness(2001)]%
        {noy2001ontology}
\bibfield{author}{\bibinfo{person}{Natalya~F. Noy} {and}
  \bibinfo{person}{Deborah~L. McGuinness}.} \bibinfo{year}{2001}\natexlab{}.
\newblock \bibinfo{booktitle}{\emph{Ontology Development 101: A Guide to
  Creating Your First Ontology}}.
\newblock \bibinfo{type}{{T}echnical {R}eport} KSL-01-05.
  \bibinfo{institution}{Stanford Knowledge Systems Laboratory}.
\newblock


\bibitem[{Open5GS}(nd)]%
        {open5gs}
\bibfield{author}{\bibinfo{person}{{Open5GS}}.} \bibinfo{year}{n.d}\natexlab{}.
\newblock \bibinfo{title}{{Open5GS}: Open-Source {5G} Core and {EPC}}.
\newblock \bibinfo{howpublished}{Project website}.
\newblock
\shownote{Accessed 2026-09-03}.
\newblock
\urldef\tempurl%
\url{https://open5gs.org}
\showURL{%
\tempurl}


\bibitem[Pan et~al\mbox{.}(2024)]%
        {raglog2023}
\bibfield{author}{\bibinfo{person}{Jonathan Pan}, \bibinfo{person}{Swee~Liang
  Wong}, {and} \bibinfo{person}{Yidi Yuan}.} \bibinfo{year}{2024}\natexlab{}.
\newblock \showarticletitle{{RAGLog}: Log Anomaly Detection using Retrieval
  Augmented Generation}. In \bibinfo{booktitle}{\emph{2024 {IEEE} World Forum
  on Public Safety Technology ({WFPST})}}. \bibinfo{publisher}{IEEE},
  \bibinfo{pages}{169--174}.
\newblock


\bibitem[Pourreza and Rafiei(2023)]%
        {dinsql2023}
\bibfield{author}{\bibinfo{person}{Mohammadreza Pourreza} {and}
  \bibinfo{person}{Davood Rafiei}.} \bibinfo{year}{2023}\natexlab{}.
\newblock \showarticletitle{{DIN-SQL}: Decomposed In-Context Learning of
  Text-to-{SQL} with Self-Correction}. In \bibinfo{booktitle}{\emph{Advances in
  Neural Information Processing Systems}}, Vol.~\bibinfo{volume}{36}.
  \bibinfo{pages}{36339--36348}.
\newblock


\bibitem[Raasveldt and M{\"u}hleisen(2019)]%
        {raasveldt2019duckdb}
\bibfield{author}{\bibinfo{person}{Mark Raasveldt} {and}
  \bibinfo{person}{Hannes M{\"u}hleisen}.} \bibinfo{year}{2019}\natexlab{}.
\newblock \showarticletitle{{DuckDB}: An Embeddable Analytical Database}. In
  \bibinfo{booktitle}{\emph{Proceedings of the 2019 International Conference on
  Management of Data}}. \bibinfo{publisher}{Association for Computing
  Machinery}, \bibinfo{pages}{1981--1984}.
\newblock


\bibitem[Samarakoon et~al\mbox{.}(2026)]%
        {samarakoon2026prism}
\bibfield{author}{\bibinfo{person}{Sehan Samarakoon}, \bibinfo{person}{Nitinder
  Mohan}, {and} \bibinfo{person}{Fernando Kuipers}.}
  \bibinfo{year}{2026}\natexlab{}.
\newblock \showarticletitle{{PRISM}: Cross-Layer Observability Framework for
  Mobile Core Networks}. In \bibinfo{booktitle}{\emph{Proceedings of the 2026
  {IFIP} Networking Conference}}. \bibinfo{publisher}{IEEE},
  \bibinfo{pages}{1--9}.
\newblock
\showISBNx{9783903176829}


\bibitem[Sana et~al\mbox{.}(2026)]%
        {sana2025telelogs}
\bibfield{author}{\bibinfo{person}{Mohamed Sana}, \bibinfo{person}{Nicola
  Piovesan}, \bibinfo{person}{Antonio De~Domenico}, \bibinfo{person}{Yibin
  Kang}, \bibinfo{person}{Haozhe Zhang}, \bibinfo{person}{M{\'e}rouane Debbah},
  {and} \bibinfo{person}{Fadhel Ayed}.} \bibinfo{year}{2026}\natexlab{}.
\newblock \showarticletitle{Reasoning Language Models for Root Cause Analysis
  in {5G} Wireless Networks}. In \bibinfo{booktitle}{\emph{2026 {IEEE}
  International Conference on Machine Learning for Communication and Networking
  ({ICMLCN})}}. \bibinfo{publisher}{IEEE}.
\newblock


\bibitem[Scholak et~al\mbox{.}(2021)]%
        {scholak2021picard}
\bibfield{author}{\bibinfo{person}{Torsten Scholak}, \bibinfo{person}{Nathan
  Schucher}, {and} \bibinfo{person}{Dzmitry Bahdanau}.}
  \bibinfo{year}{2021}\natexlab{}.
\newblock \showarticletitle{{PICARD}: Parsing Incrementally for Constrained
  Auto-Regressive Decoding from Language Models}. In
  \bibinfo{booktitle}{\emph{Proceedings of the 2021 Conference on Empirical
  Methods in Natural Language Processing}}. \bibinfo{publisher}{Association for
  Computational Linguistics}, \bibinfo{pages}{9895--9901}.
\newblock


\bibitem[Seshasayee et~al\mbox{.}(2026)]%
        {scout}
\bibfield{author}{\bibinfo{person}{Sushila Seshasayee}, \bibinfo{person}{Ushasi
  Ghosh}, \bibinfo{person}{Qingyuan Zheng}, \bibinfo{person}{Umesh Bellur},
  {and} \bibinfo{person}{Dinesh Bharadia}.} \bibinfo{year}{2026}\natexlab{}.
\newblock \showarticletitle{Scout: User Plane Telemetry for {NextG} Cellular
  Networks}. In \bibinfo{booktitle}{\emph{Proceedings of the 27th International
  Workshop on Mobile Computing Systems and Applications}}.
  \bibinfo{publisher}{Association for Computing Machinery},
  \bibinfo{address}{New York, NY, USA}, \bibinfo{pages}{19--24}.
\newblock


\bibitem[{Software Radio Systems}(nd)]%
        {srsran}
\bibfield{author}{\bibinfo{person}{{Software Radio Systems}}.}
  \bibinfo{year}{n.d}\natexlab{}.
\newblock \bibinfo{title}{{srsRAN} Project: Open-Source {5G} {RAN}}.
\newblock \bibinfo{howpublished}{Project website}.
\newblock
\shownote{Accessed 2026-09-03}.
\newblock
\urldef\tempurl%
\url{https://www.srsran.com}
\showURL{%
\tempurl}


\bibitem[{Strands Agents}(2025)]%
        {strands_sdk}
\bibfield{author}{\bibinfo{person}{{Strands Agents}}.}
  \bibinfo{year}{2025}\natexlab{}.
\newblock \bibinfo{title}{Strands Agents {SDK}}.
\newblock \bibinfo{howpublished}{\url{https://strandsagents.com/}}.
\newblock
\shownote{Accessed: 2026-05-07}.
\newblock


\bibitem[van~der Aalst(2016)]%
        {processmining2016}
\bibfield{author}{\bibinfo{person}{Wil M.~P. van~der Aalst}.}
  \bibinfo{year}{2016}\natexlab{}.
\newblock \bibinfo{booktitle}{\emph{Process Mining: Data Science in Action}
  (\bibinfo{edition}{2} ed.)}.
\newblock \bibinfo{publisher}{Springer}, \bibinfo{address}{Berlin, Germany}.
\newblock


\bibitem[Wang et~al\mbox{.}(2020)]%
        {wang2020ratsql}
\bibfield{author}{\bibinfo{person}{Bailin Wang}, \bibinfo{person}{Richard
  Shin}, \bibinfo{person}{Xiaodong Liu}, \bibinfo{person}{Oleksandr Polozov},
  {and} \bibinfo{person}{Matthew Richardson}.} \bibinfo{year}{2020}\natexlab{}.
\newblock \showarticletitle{{RAT-SQL}: Relation-Aware Schema Encoding and
  Linking for Text-to-{SQL} Parsers}. In \bibinfo{booktitle}{\emph{Proceedings
  of the 58th Annual Meeting of the Association for Computational
  Linguistics}}. \bibinfo{publisher}{Association for Computational
  Linguistics}, \bibinfo{address}{Online}, \bibinfo{pages}{7567--7578}.
\newblock


\bibitem[Wang et~al\mbox{.}(2026)]%
        {wang2026lognlq}
\bibfield{author}{\bibinfo{person}{Juepeng Wang}, \bibinfo{person}{Jinyang
  Liu}, \bibinfo{person}{Zhuangbin Chen}, {and} \bibinfo{person}{Zibin Zheng}.}
  \bibinfo{year}{2026}\natexlab{}.
\newblock \bibinfo{title}{{LogNLQ}: Natural-Language Log Querying with
  Parser-Induced and Semantically Grounded Schemas}.
\newblock \bibinfo{howpublished}{arXiv preprint arXiv:2607.03884}.
\newblock


\bibitem[Xu et~al\mbox{.}(2024)]%
        {divlog2024}
\bibfield{author}{\bibinfo{person}{Junjielong Xu}, \bibinfo{person}{Ruichun
  Yang}, \bibinfo{person}{Yintong Huo}, \bibinfo{person}{Chengyu Zhang}, {and}
  \bibinfo{person}{Pinjia He}.} \bibinfo{year}{2024}\natexlab{}.
\newblock \showarticletitle{{DivLog}: Log Parsing with Prompt Enhanced
  In-Context Learning}. In \bibinfo{booktitle}{\emph{Proceedings of the
  {IEEE}/{ACM} 46th International Conference on Software Engineering}}.
  \bibinfo{publisher}{Association for Computing Machinery}, Article
  \bibinfo{articleno}{199}, \bibinfo{numpages}{12}~pages.
\newblock


\bibitem[Yang et~al\mbox{.}(2006)]%
        {perracotta2006}
\bibfield{author}{\bibinfo{person}{Jinlin Yang}, \bibinfo{person}{David Evans},
  \bibinfo{person}{Deepali Bhardwaj}, \bibinfo{person}{Thirumalesh Bhat}, {and}
  \bibinfo{person}{Manuvir Das}.} \bibinfo{year}{2006}\natexlab{}.
\newblock \showarticletitle{{Perracotta}: Mining Temporal {API} Rules from
  Imperfect Traces}. In \bibinfo{booktitle}{\emph{Proceedings of the 28th
  International Conference on Software Engineering}}.
  \bibinfo{publisher}{Association for Computing Machinery},
  \bibinfo{pages}{282--291}.
\newblock


\bibitem[Yao et~al\mbox{.}(2023)]%
        {react2023}
\bibfield{author}{\bibinfo{person}{Shunyu Yao}, \bibinfo{person}{Jeffrey Zhao},
  \bibinfo{person}{Dian Yu}, \bibinfo{person}{Nan Du}, \bibinfo{person}{Izhak
  Shafran}, \bibinfo{person}{Karthik Narasimhan}, {and} \bibinfo{person}{Yuan
  Cao}.} \bibinfo{year}{2023}\natexlab{}.
\newblock \showarticletitle{{ReAct}: Synergizing Reasoning and Acting in
  Language Models}. In \bibinfo{booktitle}{\emph{International Conference on
  Learning Representations (ICLR)}}.
\newblock


\bibitem[Yu et~al\mbox{.}(2018)]%
        {yu2018spider}
\bibfield{author}{\bibinfo{person}{Tao Yu}, \bibinfo{person}{Rui Zhang},
  \bibinfo{person}{Kai Yang}, \bibinfo{person}{Michihiro Yasunaga},
  \bibinfo{person}{Dongxu Wang}, \bibinfo{person}{Zifan Li},
  \bibinfo{person}{James Ma}, \bibinfo{person}{Irene Li},
  \bibinfo{person}{Qingning Yao}, \bibinfo{person}{Shanelle Roman},
  \bibinfo{person}{Zilin Zhang}, {and} \bibinfo{person}{Dragomir Radev}.}
  \bibinfo{year}{2018}\natexlab{}.
\newblock \showarticletitle{{Spider}: A Large-Scale Human-Labeled Dataset for
  Complex and Cross-Domain Semantic Parsing and Text-to-{SQL} Task}. In
  \bibinfo{booktitle}{\emph{Proceedings of the 2018 Conference on Empirical
  Methods in Natural Language Processing}}. \bibinfo{publisher}{Association for
  Computational Linguistics}, \bibinfo{address}{Brussels, Belgium},
  \bibinfo{pages}{3911--3921}.
\newblock


\bibitem[Yuan et~al\mbox{.}(2026)]%
        {yuan2026telecomkgrag}
\bibfield{author}{\bibinfo{person}{Dun Yuan}, \bibinfo{person}{Hao Zhou},
  \bibinfo{person}{Xue Liu}, \bibinfo{person}{Hao Chen}, \bibinfo{person}{Yan
  Xin}, {and} \bibinfo{person}{Jianzhong~Charlie Zhang}.}
  \bibinfo{year}{2026}\natexlab{}.
\newblock \showarticletitle{Enhancing Large Language Models ({LLMs}) for
  Telecom Using Dynamic Knowledge Graphs and Explainable Retrieval-Augmented
  Generation}.
\newblock \bibinfo{journal}{\emph{{IEEE} Wireless Communications}}
  \bibinfo{volume}{33}, \bibinfo{number}{5} (\bibinfo{year}{2026}),
  \bibinfo{pages}{284--292}.
\newblock


\bibitem[Zheng et~al\mbox{.}(2025)]%
        {phoenix5g}
\bibfield{author}{\bibinfo{person}{Qingyuan Zheng}, \bibinfo{person}{Ushasi
  Ghosh}, \bibinfo{person}{Ali Mamaghani}, \bibinfo{person}{Srinivas
  Shakkottai}, {and} \bibinfo{person}{Dinesh Bharadia}.}
  \bibinfo{year}{2025}\natexlab{}.
\newblock \showarticletitle{{PHOENIX}: Protocol State Machine Recovery from
  Events in {5G} Logs}. In \bibinfo{booktitle}{\emph{Proceedings of the 16th
  {ACM} Workshop on Wireless of the Students, by the Students, for the
  Students}}. \bibinfo{publisher}{Association for Computing Machinery},
  \bibinfo{address}{New York, NY, USA}, \bibinfo{pages}{7--9}.
\newblock


\end{thebibliography}

\clearpage
\appendix
\label{budget:appendix-start}
\section{Results by Model, Variant and Question Family}
\label{app:families}

Tables~\ref{tab:families-acc} and~\ref{tab:cost} report results for each model,
variant, and question form over the 300 tasks pooled across the three
captures. Family sizes are 84 event counts (EC), 83 matched counts (MC),
83 mean latencies (ML), and 50 latency spreads (LS). The first three
families span all captures, while latency spread covers A and B.
Table~\ref{tab:losses} combines both forms into 600 question-form instances
per model and variant, separating correct, wrong, and unanswered outcomes.

\begin{table}[h]
  \caption{Accuracy (\%) pooled by question family: event count (EC), matched
  count (MC), mean latency (ML), and latency spread (LS). \emph{All} covers
  300 tasks across three captures. LS covers 50 tasks from A and B.}
  \label{tab:families-acc}
  \small
  \setlength{\tabcolsep}{4pt}
  \begin{tabular}{llrrrrrcrrrrr}
  \toprule
  & & \multicolumn{5}{c}{Technical} & & \multicolumn{5}{c}{Natural language} \\
  \cmidrule{3-7}\cmidrule{9-13}
  Model & Var. & EC & MC & ML & LS & All & & EC & MC & ML & LS & All \\
  \midrule
  granite-4.2-8b & A1 & 87 & 84 & 45 & 24 & 64.0 &  & 10 & 4 & 0 & 2 & 4.0 \\
   & A2 & 86 & 86 & 51 & 44 & 69.0 &  & 24 & 11 & 2 & 2 & 10.7 \\
   & A3 & 87 & 86 & 49 & 48 & 69.7 &  & 23 & 11 & 4 & 2 & 10.7 \\
   & A4 & 80 & 81 & 72 & 66 & 75.7 &  & 77 & 69 & 55 & 34 & 61.7 \\
   & A5 & 98 & 75 & 78 & 62 & 80.0 &  & 89 & 73 & 52 & 32 & 65.0 \\
  \midrule
  gemma-4-31b & A1 & 75 & 65 & 64 & 54 & 65.7 &  & 57 & 43 & 31 & 28 & 41.3 \\
   & A2 & 76 & 75 & 63 & 58 & 69.0 &  & 37 & 52 & 31 & 16 & 36.0 \\
   & A3 & 79 & 89 & 78 & 60 & 78.3 &  & 52 & 49 & 35 & 30 & 43.0 \\
   & A4 & 89 & 75 & 92 & 88 & 85.7 &  & 86 & 83 & 80 & 68 & 80.3 \\
   & A5 & 100 & 94 & 98 & 100 & 97.7 &  & 95 & 86 & 88 & 78 & 87.7 \\
  \midrule
  gpt-oss & A1 & 88 & 75 & 73 & 64 & 76.3 &  & 50 & 41 & 34 & 20 & 38.0 \\
   & A2 & 89 & 78 & 67 & 46 & 73.0 &  & 54 & 51 & 29 & 18 & 40.0 \\
   & A3 & 86 & 82 & 67 & 54 & 74.3 &  & 50 & 45 & 33 & 10 & 37.0 \\
   & A4 & 86 & 71 & 66 & 74 & 74.3 &  & 76 & 67 & 70 & 44 & 66.7 \\
   & A5 & 89 & 83 & 75 & 84 & 82.7 &  & 83 & 77 & 63 & 58 & 71.7 \\
  \midrule
  gpt-6.1-terra & A1 & 98 & 100 & 100 & 100 & 99.3 &  & 95 & 98 & 93 & 76 & 92.0 \\
   & A2 & 94 & 96 & 98 & 98 & 96.3 &  & 93 & 98 & 90 & 74 & 90.3 \\
   & A3 & 99 & 100 & 100 & 100 & 99.7 &  & 95 & 98 & 89 & 82 & 92.0 \\
   & A4 & 100 & 72 & 90 & 80 & 86.3 &  & 92 & 67 & 88 & 72 & 80.7 \\
   & A5 & 95 & 96 & 96 & 96 & 96.0 &  & 87 & 90 & 92 & 82 & 88.3 \\
  \bottomrule
\end{tabular}

\end{table}

\begin{table}[h]
  \caption{Tokens per question $\cdot$ tokens per correct answer, aggregated
  across the three captures. Each ratio uses total tokens divided by the
  corresponding number of questions or correct answers.}
  \label{tab:cost}
  \small
  \begin{tabular}{llrrrrr}
  \toprule
  Model & Questions & A1 & A2 & A3 & A4 & A5 \\
  \midrule
  granite-4.2-8b & Technical & 167k $\cdot$ 262k & 145k $\cdot$ 210k & 182k $\cdot$ 262k & 116k $\cdot$ 153k & 95k $\cdot$ 119k \\
   & Natural & 33k $\cdot$ 832k & 102k $\cdot$ 953k & 161k $\cdot$ 1510k & 102k $\cdot$ 165k & 78k $\cdot$ 120k \\
  \midrule
  gemma-4-31b & Technical & 53k $\cdot$ 81k & 41k $\cdot$ 59k & 35k $\cdot$ 45k & 18k $\cdot$ 21k & 24k $\cdot$ 25k \\
   & Natural & 116k $\cdot$ 280k & 123k $\cdot$ 340k & 110k $\cdot$ 255k & 21k $\cdot$ 26k & 24k $\cdot$ 27k \\
  \midrule
  gpt-oss & Technical & 50k $\cdot$ 65k & 46k $\cdot$ 63k & 76k $\cdot$ 103k & 46k $\cdot$ 62k & 59k $\cdot$ 71k \\
   & Natural & 135k $\cdot$ 354k & 129k $\cdot$ 323k & 212k $\cdot$ 573k & 46k $\cdot$ 69k & 61k $\cdot$ 85k \\
  \midrule
  gpt-6.1-terra & Technical & 16k $\cdot$ 16k & 16k $\cdot$ 16k & 17k $\cdot$ 17k & 23k $\cdot$ 27k & 26k $\cdot$ 27k \\
   & Natural & 31k $\cdot$ 33k & 31k $\cdot$ 34k & 32k $\cdot$ 35k & 23k $\cdot$ 29k & 26k $\cdot$ 30k \\
  \bottomrule
\end{tabular}

\end{table}

\begin{table}[h]
  \caption{A4 and A5 outcomes over 600 question-form instances per model and
  variant, combining the three captures. No answer denotes an attempt with no
  returned answer, including agent or execution failures.}
  \label{tab:losses}
  \small
  \begin{tabular}{llrrr}
  \toprule
  Model & Variant & Correct & Answered wrong & No answer \\
  \midrule
  granite-4.2-8b & A4 & 412 & 69 & 119 \\
   & A5 & 435 & 46 & 119 \\
  gemma-4-31b & A4 & 498 & 73 & 29 \\
   & A5 & 556 & 23 & 21 \\
  gpt-oss & A4 & 423 & 117 & 60 \\
   & A5 & 463 & 74 & 63 \\
  \midrule
  gpt-6.1-terra & A4 & 501 & 92 & 7 \\
   & A5 & 553 & 33 & 14 \\
  \bottomrule
\end{tabular}

\end{table}

\section{Prompts}
\label{app:prompts}

Role-specific prompt excerpts cover answer conventions, evidence selection,
and execution. Task messages supply the question, interpretation, plan, and
selected ontology context.

\paragraph{Shared answer conventions.}
These instructions give the Planner and Executor the computation rule in
\S\ref{sec:truth}. Direct-access variants A1--A3 receive the same rules.
\begin{lstlisting}[style=tap]
- An interval runs from a start event to an end event among one user's rows. Each start is
  paired with the first end whose timestamp is at or after its own. One end may close more
  than one start. A start with no end at or after it is left out.
- A matched count is the number of starts that were paired.
- A standard deviation or a variance is the population form.
- A bearer restriction removes the rows that state an excluded bearer. A row that states
  no bearer is kept. [...]
\end{lstlisting}

\paragraph{Translator.}
The Translator identifies the computation and matches event meanings and
boundaries, such as enqueue/dequeue and start/end. It returns a structured
question to the Planner, avoiding reparsing, or an error naming candidate
events if the request is ambiguous.

\paragraph{Planning the evidence.}
The Planner places restrictions on the appropriate templates, uses identifier
bridges for absent fields, and fixes the pairing convention before execution.
\begin{lstlisting}[style=tap]
- If a resolved event carries a disambiguator, the term matched several templates differing on
  that attribute and the query did not say which. Filter on the attribute if the query names
  a value; otherwise return ambiguous rather than scanning every candidate, which would double-count.
- `constraints` states where each restriction in the question applies, for every selected
  template. Follow its status:
  apply_here: place the predicate on that template.
  apply_through_bridge: `bridges` names a template that carries both the missing field and a key
  the selected template exposes. Scan the bridge template with the predicate and restrict the
  selected template with a semi_join on that key. [...]
- Pair the two ends of an interval with pair_nearest_after, as the conventions define it:
  partition_by the user field when both sides carry it and by nothing otherwise, order_by ts, [...]
\end{lstlisting}

\paragraph{Executing the accepted plan.}
The Executor maps the chosen relations and operations to SQL while preserving
the plan's evidence selection, pairing rule, and requested statistic.
\par\noindent\begin{minipage}{\linewidth}
\begin{lstlisting}[style=tap]
Execute the plan without redoing planning. Do not silently change its templates, predicates,
joins, pairing strategy, aggregation, units, or requested ordering. [...]
- pair_nearest_after: for each left row keep the first right row at or after it in the stated
  order, within equal partition keys. In DuckDB this is
  FROM left_rows l ASOF JOIN right_rows r ON l.key = r.key AND r.ts >= l.ts, [...]
- aggregate: stddev is STDDEV_POP and variance is VAR_POP;
\end{lstlisting}
\end{minipage}\par

\paragraph{Versions used in the experiments.}
The frontier model's A4/A5 Planner uses revised handling of conflicting
template candidates. Gemma A4, GPT-OSS A5, and some Granite A5 runs use an
earlier Executor prompt without the explicit instruction to filter both
inputs before ASOF pairing. The pairing direction and shared answer
conventions are unchanged. The artifact provides complete prompt modules
and records the version hash for each run.

\section{Question Generation and Verification}
\label{app:questions}

The technical candidate questions specify a computation over events in one
capture. Each names one or two instrumentation markers, a user restriction,
a bearer scope, and the requested count or latency statistic. Candidate sets
retain the question identifier, answer, and verification record for that
capture. The pool loader removes unverified entries and duplicate identifiers
or question texts before constructing the paired benchmark.

A separate language model produced the natural-language form from the
technical wording, without access to the LENS code, ontology, or event
descriptions. It was asked to describe functions rather than markers using
standard 5G knowledge. Capture C reuses wording
already established for the same technical templates in A and B. The paired
benchmark retains templates with counterparts and preserves each task's
identifier, user restriction, statistic, and answer.

Selection covers distinct question templates before repeating them and
rotates users. It fills 25 tasks per analytical family in A and B, and
34 event-count, 33 matched-count, and 33 mean-latency tasks in C.
The instrument focuses on nonzero answers in these four families. Drop
counts, special pairing diagnostics, ranking, threshold, composite, and
field-lookup questions remain outside this selection. The selection records
identify each source template so that both question forms can be traced
back to the same candidate.

An independent verification script selects an event's rows for the requested
user and excludes signalling bearers. Tunnel events lacking a user field are
attributed through logged tunnel-to-user relationships. After the user
restriction, each start pairs with the first end at or after it. An end may
close several starts, and an unmatched start contributes nothing. Latency
differences and standard deviations use microseconds, while population
variance uses microseconds squared. Where both events expose sequence
numbers, the script also checks the upstream alternative that restricts
both sides to sequence numbers seen at both ends. Eligibility requires
agreement with the stored answer within the numerical tolerance and
independence from that additional restriction.
The audit records exclusions and their reasons. Human verification covers
the answers and both question forms, including their intended equivalence.
This verification establishes the benchmark answers, while
\S\ref{sec:scoring} specifies how model outputs are scored against them.

\section{Ontology Entries for the Worked Example}
\label{app:ontology}

The plan in \S\ref{sec:example} uses DL\_GTP\_START and DL\_GTP\_END as
endpoints and DL\_CU\_F1-U\_END to associate tunnels with user~0. Below are
compact catalogue entries, translation descriptions, capture C contracts,
and the observed transition.

\paragraph{Reviewed meaning and field semantics.}
The event catalogue connects an implementation marker to its protocol
objects and field meanings. This domain entry gives the Translator and
Planner the semantics used to interpret the capture's templates.
\par\noindent\begin{minipage}{\linewidth}
\begin{lstlisting}[style=tap]
event:            DL_GTP_START
attributes:       layer GTP, direction DL, stage START, family DL_GTP
standardization:  implementation-defined event name
summary:          Observed Scout start marker around local downlink GTP processing.
protocol objects: GTP-U tunnel; GTP-U PDU or T-PDU
field bindings:   pdu_len -> contextual PDU length
                  teid    -> GTP-U tunnel endpoint identifier
pairings:         DL_GTP_END (paired end, verified)
3GPP evidence:    TS 29.281 v17.5.0 cl. 3.1 (defines GTP-U tunnels, TEID, G-PDU, T-PDU;
                    does not define the Scout marker)
                  TS 29.281 v17.5.0 cl. 5 (GTP-U header: TEID and PDU length)
review:           verified
\end{lstlisting}
\end{minipage}\par

\paragraph{Descriptions used for translation.}
The Translator compares the question with these functional descriptions to
select the requested events and their start or end roles.
\begin{lstlisting}[style=tap]
DL_GTP_START    The base station begins processing a downlink packet received through
                the core-network tunnel, removing the tunnel header.
DL_GTP_END      Tunnel processing of a downlink packet is finished: the user's packet
                has been unwrapped and its QoS flow is known.
DL_CU_F1-U_END  The central unit hands the packet to the bearer that carries it across
                to the distributed unit.
\end{lstlisting}

\paragraph{Contracts used for evidence planning.}
The capture-specific contracts expose each template's fields and attributes.
They let the Planner identify where a user restriction can be applied
directly and where another record form must supply the association.
\begin{lstlisting}[style=tap]
5GT0025  [TM_METRICS] [DL_GTP_START] pdu_len=<*> teid=<*>
         22,439 rows; fields pdu_len, teid
         component GTPU, layer GTP, direction DL, stage START, bearer: any
5GT0027  ue=<*> DL teid=<*> [TM_METRICS] [DL_GTP_END] sdu_len=<*> qos_flow=<*> sn=<*>
         22,439 rows; fields ue, teid, sdu_len, qfi, sn
         component GTPU, layer GTP, direction DL, stage END, bearer: any
5GT0010  ue=<*> DRB1 ul-teid=<*> [TM_METRICS] [DL_CU_F1-U_END] Passing PDU to DU
           bearer. {Addr=<*> TEID=<*>}
         22,439 rows; fields ue, teid, addr
         component CU-F1-U, layer CU, direction DL, stage END, bearer DRB
\end{lstlisting}

\paragraph{Observed execution relationship.}
The following transition associates the start and end templates through
recurring tunnel identifiers in the capture.

\begin{lstlisting}[style=tap]
5GT0025 -> 5GT0027 on teid: 22,374 of 22,439 starts followed, confidence 0.997,
           gap 1 to 8 lines (mean 1.05), 8 distinct tunnel ids
\end{lstlisting}
The contract of \texttt{5GT0025} has no \texttt{ue} field, so the Planner
uses \texttt{5GT0010}, which carries both \texttt{ue} and \texttt{teid}, to
identify user~0's tunnel records. The semi-join supplies the plan's restricted
starts, while \texttt{5GT0027} is restricted directly by its user field.
The observed transition links processing stages through \texttt{teid}.
The plan applies the pairing convention in \S\ref{sec:truth} to these sets,
with no additional user partition because the starts lack that field,
and counts the matched starts.

\section{Artifact Summary}
\label{app:artifacts}

The released OSF artifact~\citep{lens_osf_artifact} provides capture and
question manifests, paired technical and natural-language questions with
checked answers, agent prompts, ontology inputs, and processed results.
The paired question identifiers connect the two wordings to the same task,
and the manifests identify the capture against which its answer was checked.
The implementation is available through the anonymous repository at
\url{https://anonymous.4open.science/r/LENS-CoNEXT27/}.
Together, these materials specify the system inputs, evaluated questions,
and reported comparisons.

\label{budget:appendix-end}

\end{document}